\documentclass[11pt]{article}
\usepackage[preprint]{acl}
\usepackage{times}
\usepackage{latexsym}
\usepackage{booktabs}
\usepackage{multirow}
\usepackage{graphicx}
\usepackage{amsmath}
\usepackage{url}
\usepackage{xcolor}
\usepackage{array}
\usepackage{tabularx}
\usepackage{adjustbox}
\usepackage{makecell}
\usepackage{capt-of}
\graphicspath{{figures/}}
\title{PAVER: Turning Multi-LLM Agreement into Higher-Yield Biomedical Review Queues}

\author{
 \textbf{Shuheng Cao\textsuperscript{1,*}},
 \textbf{Ruiqi Chen\textsuperscript{2,*}},
 \textbf{Renjie Cao\textsuperscript{3}},
 \textbf{Weijia Zhang\textsuperscript{4}},
 \textbf{Zhenhao Zhang\textsuperscript{5}},
\\
 \textbf{Siyu Zhang\textsuperscript{1}},
 \textbf{Hanqing Wang\textsuperscript{6}},
 \textbf{Edward Wang\textsuperscript{1}},
 \textbf{Yunze Xiao\textsuperscript{7}}
\\
\\
 \textsuperscript{1}University of California, San Diego,
 \textsuperscript{2}University of Michigan,
 \textsuperscript{3}Boston College,
 \textsuperscript{4}Yale University,
\\
 \textsuperscript{5}Tsinghua University,
 \textsuperscript{6}The Hong Kong University of Science and Technology (Guangzhou),
\\
 \textsuperscript{7}Carnegie Mellon University
\\
 \href{mailto:s8cao@ucsd.edu}{\texttt{s8cao@ucsd.edu}},
 \href{mailto:ruiqich@umich.edu}{\texttt{ruiqich@umich.edu}}
\\
 \small{\textsuperscript{*}Equal contribution.}
}

\begin{document}
\maketitle

\begin{abstract}
Multi-LLM extraction often surfaces more biomedical entity candidates than experts can review, making review order consequential. Raw vote counts tie distinct candidates, while strict consensus drops valid minority mentions. We introduce PAVER (Panel-Aware Verification for Entity Review), a lightweight supervised scorer combining panel support with gold-free candidate metadata (mention form, surface availability, and entity type) to predict corpus-convention compatibility. On our five-corpus benchmark of 23{,}700 aligned candidate rows from eight LLMs across 2{,}500 documents, PAVER-base beats voting, probabilistic aggregators, and zero-shot LLM verification. At 1{,}275 reviews, it surfaces 1{,}207 corpus-compatible rows versus 1{,}015 for agreement-of-four (74\% fewer false positives), with gains persisting beyond unanimity and under exact-span alignment. Equal-weight fusion with BiomedBERT lifts AUROC from 0.933 to 0.949 (0.953 with matched Full PAVER) and cuts top-1{,}340 false positives by 56--63\% (from 54 to 24 and 20). Standalone Full PAVER matches BiomedBERT on identical training rows (0.929 vs.\ 0.933 AUROC, 0.934 refitted) while scoring 414--518$\times$ faster on CPU than the encoders from precomputed base features. Adding BERN2 lifts corpus recall to 0.709, and panel-derived ranking transfers across five held-out corpora without target labels, exceeding fine-tuned encoders by 0.17--0.24 macro AUROC.
\end{abstract}
\section{Introduction}
Biomedical resource construction requires both surfacing entity candidates and prioritizing which ones deserve early expert attention. Pooling outputs from an LLM panel broadens candidate recall \citep{luo2022biogpt,nagar2024llms}, yet creates a review-ordering bottleneck whenever surfaced candidates exceed curator capacity \citep{liu2025supporting}. Because every candidate reviewed before database insertion occupies a fixed slot, the practical goal is to concentrate corpus-compatible mentions within the available review budget.

Panel agreement provides useful evidence, but raw vote counts are an incomplete review policy. Strict consensus restricts attention to a small high-agreement core and drops valid minority-supported mentions. Candidates sharing the same vote count also differ in which models support them, mention morphology, and match to the source text, meaning higher agreement does not guarantee compatibility with target conventions. These signals motivate learning review priorities jointly from panel support and candidate metadata, both within and across vote levels.

\begin{figure*}[t]
\centering
\includegraphics[width=\textwidth]{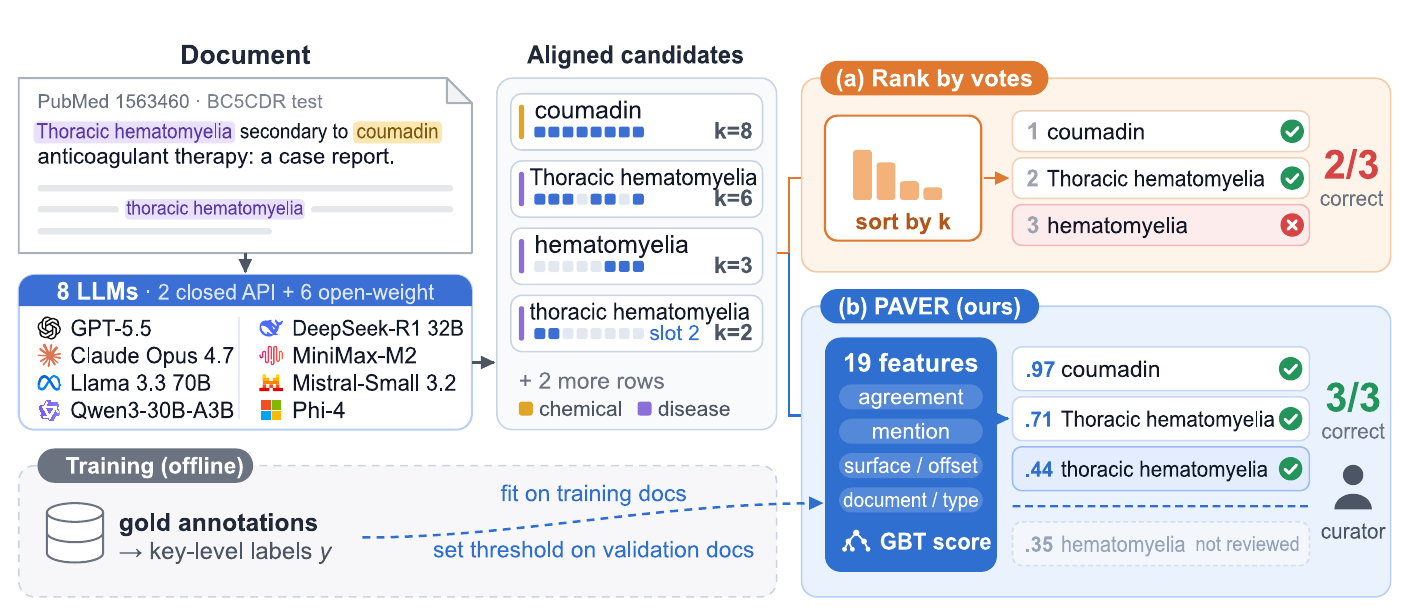}
\caption{PAVER-base turns extraction evidence into review priorities. At a budget of three candidate rows, vote ranking includes two corpus-compatible rows and PAVER-base includes three by ranking a lower-agreement candidate above a higher-agreement boundary variant. Check marks denote evaluation labels. The two forms of \emph{thoracic hematomyelia} occupy separate output-order slots of one normalized key. Gold labels supervise fitting and threshold selection on separate training and validation documents.}
\label{fig:teaser}
\end{figure*}

We introduce PAVER (Panel-Aware Verification for Entity Review), a lightweight supervised scorer that combines panel support with gold-free candidate metadata computed from the source text and extractor outputs. Because biomedical corpora differ in entity types, boundaries, and granularity \citep{leaman2026benchmarks}, PAVER predicts \emph{corpus-convention correctness}, or compatibility with a target resource's annotations. As Figure~\ref{fig:teaser} illustrates, PAVER-base can prioritize a valid lower-agreement mention over a higher-agreement boundary variant. PAVER only orders candidates, leaving every accept, edit, or reject decision to human curators with the retained evidence.

This study makes three contributions.
\begin{enumerate}
    \item \textbf{Benchmark and protocol.} We build a five-corpus benchmark of 23{,}700 aligned candidate rows from eight LLMs across 2{,}500 biomedical documents, preserving panel support and repeated mentions under document-separated evaluation. Alongside key-level yield and multiset corpus recovery, gold-free pre-scoring occurrence alignment enables occurrence-level exact-span evaluation.
    \item \textbf{Higher-yield review queues.} PAVER-base outperforms voting rules, probabilistic label aggregators, and zero-shot LLM verification. At a budget of 1{,}275 reviews, it surfaces 192 more corpus-compatible rows than agreement-of-four (1{,}207 vs.\ 1{,}015), cutting false positives by 74\%, with gains persisting beyond the unanimous core and expanding exact-span review nearly sixfold over unanimity at P95.
    \item \textbf{Complementarity, speed, and transfer.} Structured panel evidence complements contextual verification: equal-weight fusion with BiomedBERT lifts AUROC from 0.933 to 0.949 (0.953 with matched Full PAVER) and cuts top-1{,}340 false positives by 56--63\%, confirmed by serialization, stacking, and supervised NER controls. Standalone Full PAVER matches BiomedBERT on identical training rows while scoring 414--518$\times$ faster on CPU than the encoders from precomputed base features. Integrating BERN2 lifts corpus recall to 0.709, and panel-derived ranking transfers without target labels across five held-out corpora, exceeding fine-tuned encoders by 0.17--0.24 macro AUROC.
\end{enumerate}
\section{Related Work}
\paragraph{Biomedical extraction and candidate generation.}
Biomedical NER corpora differ in entity schemas and annotation conventions \citep{li2016bc5cdr,dogan2014ncbi,smith2008biocreative,collier2004jnlpba,krallinger2015chemdner}, motivating extraction via domain encoders, generative and multi-dataset models \citep{lee2020biobert,gu2021pubmedbert,luo2022biogpt,watanabe2022auxiliary,khandelwal2022biomedical,fries2022dataset}, specialized tools like BERN2 \citep{sung2022bern2}, and LLMs \citep{nagar2024llms,obeidat2025llms,lv2025unified}. Unlike extractor-level evaluation, we hold the surfaced pool fixed to optimize curator review order and separately test source expansion for coverage.

\paragraph{Panel evidence and contextual verification.}
Ensembles and self-consistency aggregate predictions \citep{dietterich2000ensemble,wang2023selfconsistency}, and recent LLM workflows leverage consensus or disagreement for annotation review, label auditing, and ensemble inference \citep{yuan2025multillm,nahum2025labelerrors,zeng2026core}. Separately, contextual verifiers score candidates from surrounding text via fine-tuned biomedical or long-context encoders \citep{lee2020biobert,gu2021pubmedbert,warner2024modernbert}. PAVER instead treats panel support and candidate metadata as structured verification features, complementing local-text encoders through score fusion and stacking.

\paragraph{Review selection and reranking.}
Selective prediction thresholds calibrated probabilities to trade coverage for accuracy \citep{platt1999probabilistic,niculescu2005predicting,geifman2017selective,gu2023selective}, with recent work examining LLM confidence calibration \citep{lin2023uncertainty,tian2023calibration,deoliveira2025calibration,yuan2024chatgpt,cao2026medical}. Unlike active learning, which selects data to improve a model \citep{settles2008active,liu2023easal}, or learning to defer, which splits decisions between model and human \citep{madras2018defer}, PAVER prioritizes fixed-budget curation for resource construction, paralleling retrieve-and-rerank pipelines in entity linking \citep{wu2020blink}.

\section{Task Formulation and PAVER}
\label{sec:task}
\subsection{Review Workflow and Task}
Holding the surfaced candidate pool fixed, PAVER scores each candidate row produced by an extraction panel and orders rows for expert review. Curators can then operate under either a fixed review budget $B$, inspecting the top-$B$ rows, or a precision-targeted queue defined by a validation-selected score threshold $\tau$.

For each candidate row $i$, let $\mathbf{x}_i$ denote gold-free features extracted from the document and panel outputs, and let $y_i\in\{0,1\}$ denote its corpus-convention label (Section~\ref{sec:matching}). PAVER learns a probabilistic scorer
\begin{equation}
    \hat{p}_i=f_{\theta}(\mathbf{x}_i)
\end{equation}
from labeled training rows to estimate $P(y_i{=}1\mid\mathbf{x}_i)$ and ranks candidates by $\hat{p}_i$. Gold annotations supervise offline fitting, threshold selection, and evaluation, whereas inference uses only the source text and panel outputs.

\subsection{Candidate Rows}
\label{sec:candmaster}
Within each document, panel outputs are grouped by \texttt{(normalized\_text, type)}, where normalization applies Unicode and dash unification, lowercasing, Greek-letter expansion, whitespace collapsing, and boundary punctuation stripping. For each key, every provider supplies an ordered list of predictions, and the longest list sets the number of candidate rows (slots). Row $j$ aligns every provider's $j$-th output for that key with its surface, supporting span, and offsets, and its agreement count is the number of supporting providers. These slots preserve output multiplicity without requiring identical character offsets across providers. For example, if one model emits \emph{(misoprostol, chemical)} four times and another once, four rows are created and the latter supports only the first. Case variants merge under one key while boundary variants remain separate candidates, and each row adopts the surface of its first supporting provider in a fixed provider order (Appendix~\ref{app:keying}).

\paragraph{Pre-scoring occurrence alignment.}
To evaluate occurrence-level exact-span recovery alongside our primary output-order pool (Sections~\ref{sec:contextual} and~\ref{sec:cheap_panel}), we also construct a gold-free pre-aligned pool before scoring. Each provider prediction is mapped to a document span using validated character offsets, unique surface matches, or nearest-offset proximity, and repeated mentions with missing offsets are assigned to distinct document occurrences when available. Predictions mapped to the same resolved span and type are then merged into one candidate row, preserving both occurrence multiplicity and panel support without consulting gold annotations (Appendix~\ref{app:span}).

\subsection{Corpus-Convention Label}
\label{sec:matching}
Under our primary key-level convention, a candidate row is labeled positive ($y_i{=}1$) if its \texttt{(normalized\_text, type)} key appears in the same document's gold annotations and negative otherwise, measuring whether the proposed expression and type satisfy the target corpus convention. All slots of an annotated key receive a positive label, including rows beyond its gold multiplicity. To separate review yield from distinct mention coverage, multiset corpus recovery caps credit for each document key at the minimum of its selected-row count and gold occurrence count (Section~\ref{sec:metrics}): selecting three positive rows for a key annotated twice contributes three to row yield and two to multiset-capped gold recovery. For occurrence-level evaluation on the pre-aligned pool (Sections~\ref{sec:contextual} and~\ref{sec:cheap_panel}), we additionally evaluate exact-span labels, requiring both the resolved character span and entity type to match a gold mention. Post-hoc span reconciliation on the output-order pool and exact-surface label sensitivity appear in Appendices~\ref{app:span} and~\ref{app:keying}.

\subsection{PAVER Scorer}
\label{sec:paver}
PAVER-base combines 19 gold-free features across four groups (Table~\ref{tab:features}), capturing panel support breadth and composition, mention morphology, surface recoverability and offset localization evidence, and document length alongside entity category. Jointly modeling these signals lets the supervised scorer break ties within any vote level and reorder candidates across vote levels to predict corpus-convention correctness. Appendix Table~\ref{tab:feat_def} defines how each feature is computed.

\begin{table}[t]
\centering
\footnotesize
\setlength{\tabcolsep}{2pt}
\begin{tabular}{@{}>{\raggedright\arraybackslash}p{0.19\linewidth}>{\raggedright\arraybackslash}p{0.47\linewidth}>{\raggedright\arraybackslash}p{0.27\linewidth}@{}}
\toprule
Group & Inputs (count) & Cue \\
\midrule
Agreement & total, closed-model, and open-model vote counts, plus model-family diversity (4) & breadth of panel support \\
Mention & character length, token count, document repeats, and dash, slash, parenthesis, digit, Greek, and abbreviation flags (9) & fragments, abbreviations, long names \\
Surface, offset & exact and normalized document match, offsets supplied, and distinct offsets (4) & recoverability, agreement on location \\
Document, type & document length and entity type (2) & input length and entity category \\
\bottomrule
\end{tabular}
\caption{PAVER-base's 19 gold-free input features, all computed from the document text and panel outputs without gold annotations.}
\label{tab:features}
\end{table}

We instantiate the \textbf{PAVER} framework with four scorers. \textbf{PAVER-base} is a lightweight gradient-boosted tree (GBT) over the 19 base features in Table~\ref{tab:features} and serves as our primary reference scorer, while \textbf{PAVER-logistic} fits regularized logistic regression on the same inputs. \textbf{Full PAVER} extends this representation with character-level surface modeling and expanded panel statistics. Finally, \textbf{PAVER-Hybrid} extends the GBT to multi-source candidate pools by adding external extractor indicators and confidence scores. Sections~\ref{sec:baselines} and~\ref{sec:settings} define the baselines, contextual verifiers, and training protocols.

\section{Experimental Setup}
\label{sec:setup}
\subsection{Datasets and Sampling}
We sample 500 records (hereafter documents) from each of five biomedical NER datasets with seed 42, spanning eight unified entity types across abstracts in BC5CDR and sentences in the other four corpora (Table~\ref{tab:datasets}). The 2{,}000 test-split documents from BC5CDR, NCBI Disease, BC2GM, and JNLPBA form the main benchmark. Of these, 1{,}747 carry at least one candidate row, while all 253 candidate-free documents contain zero gold mentions, leaving the corpus-recall denominator unchanged. CHEMDNER is reserved strictly for transfer without supplying training or threshold-selection labels, since its public mirror exposes only a training split without reliable offsets (Appendix~\ref{app:data}).

\begin{table}[t]
\centering
\footnotesize
\setlength{\tabcolsep}{2pt}
\begin{tabular}{@{}llccl@{}}
\toprule
Dataset & Entity types & Unit & Split & Use \\
\midrule
BC5CDR & chemical, disease & abstract & test & main \\
NCBI Disease & disease & sentence & test & main \\
BC2GM & gene & sentence & test & main \\
JNLPBA & protein, DNA, RNA, & sentence & test & main \\
 & cell line, cell type & & & \\
CHEMDNER & chemical & sentence & train$^{a}$ & transf. \\
\end{tabular}

\vspace{2pt}
\begin{tabular}{@{}lrrrl@{}}
\toprule
Scorer split & Docs & Rows & Pos.\ rate & Role \\
\midrule
Train & 1{,}048 & 11{,}182 & 0.605 & fit scorers \\
Validation & 349 & 3{,}764 & 0.603 & thresholds \\
Test & 350 & 3{,}866 & 0.549 & report only \\
\midrule
Main total & 1{,}747 & 18{,}812 & 0.593 & \\
\bottomrule
\end{tabular}
\caption{Data and protocol summary. Top: datasets, unified entity types, record unit, upstream split from which 500 records were sampled (seed 42), and role. $^{a}$The CHEMDNER mirror exposes no test or development split. Bottom: the dataset-stratified 60/20/20 split over the 1{,}747 main-dataset documents carrying at least one candidate row (of 2{,}000 sampled), used for the primary scorer comparison. Rows are aligned candidate rows, and the positive rate uses the key-level label.}
\label{tab:datasets}
\end{table}

\subsection{Candidate Generation}
\label{sec:generation}
The extraction panel pairs two closed-API models, GPT-5.5 and Claude Opus 4.7, with six locally served open-weight models: Llama 3.3 70B \citep{meta2024llama33}, Qwen3-30B-A3B-Instruct \citep{yang2025qwen3}, DeepSeek-R1 32B \citep{deepseekai2025r1}, MiniMax-M2 \citep{minimax2025m2}, Mistral-Small 3.2 24B \citep{mistral2025small32}, and Phi-4 \citep{abdin2024phi4}. Each model processes all 2{,}500 documents using one shared zero-shot JSON prompt \citep{ma2026can,su2026capnav} requesting explicit mentions, supporting spans, and optional offsets without gold annotations. To evaluate unmodified extractor outputs, missing or unparsable responses yield zero predictions without post-hoc repair. Output-order alignment (Section~\ref{sec:candmaster}) produces 23{,}700 candidate rows (18{,}812 across the four main datasets). Appendix~\ref{app:prompt} gives the verbatim prompt, exclusion rules, model details, and decoding settings.

\subsection{Document Splits}
Our primary evaluation uses a dataset-stratified 60/20/20 document-level split (seed 42) of the 1{,}747 main-dataset documents with candidates, separate from upstream sampling splits (Table~\ref{tab:datasets}). All rows per document stay together, and the pre-aligned occurrence pool (Section~\ref{sec:candmaster}) shares this partition. To check for article overlap in sentence-level mirrors, we also evaluate fixed predictions on test documents disjoint from training and validation at the parent-article level (Appendix~\ref{app:ctx_controls}).

For robustness and transfer, we add three protocols. First, we repeat structured-scorer comparisons across ten document-level splits (Appendix~\ref{app:robustness}). Second, nested leave-one-dataset-out (LODO) holds out one main dataset using an inner 25\% source-validation split for threshold transfer, while CHEMDNER transfer applies the seed-42 scorer and threshold unchanged (Appendix~\ref{app:chemdner}). Third, a separate unified source-training protocol compares all five held-out targets against fine-tuned encoders and vote aggregators trained on identical source partitions without target labels (LODO and unified protocols in Appendix~\ref{app:lodo_fail}).

\subsection{Scorers and Baselines}
\label{sec:baselines}
\paragraph{Voting, calibration, and aggregation baselines.}
All primary comparisons share the same candidate rows to separate added evidence from score rescaling. Beyond fixed voting rules, raw agreement ranks by vote count $k$ ($k/8$ for calibration), while agreement-count logistic and isotonic calibration rescale $k$ without breaking ties. We also compare against unsupervised Dawid--Skene EM and supervised weighted-vote Naive Bayes over the eight provider votes, plus a zero-shot local-text LLM verifier (Jev, Appendix~\ref{app:featabl}).

\paragraph{Evidence controls.}
To isolate panel support from candidate metadata, we fit logistic and GBT controls on three restricted feature subsets: eight provider-vote indicators (vote-pattern), the four aggregate-agreement features (Table~\ref{tab:features}), and the 15 non-agreement metadata features.

\paragraph{Contextual verifiers, fusion, and controls.}
We fine-tune BioBERT v1.1 \citep{lee2020biobert}, BiomedBERT \citep{gu2021pubmedbert}, and ModernBERT-bio \citep{warner2024modernbert} on local-context inputs from the same training rows, and test parameter-free equal-weight fusion with PAVER-base or matched Full PAVER (train). Three controls distinguish panel signal from generic ensembling: vote-and-metadata serialization into BiomedBERT, five-fold document-grouped out-of-fold GBT stacking with BiomedBERT, and BiomedBERT+ModernBERT-bio averaging. We also evaluate a supervised BiomedBERT token NER verifier trained on the same gold spans, both standalone and averaged with PAVER-base on the pre-aligned pool (Section~\ref{sec:candmaster}, Appendix~\ref{app:ctx_controls}).

\paragraph{Candidate-source comparisons.}
We vary candidate sources via leave-one-model-out ablations, a six-model open-weight panel, and smaller subsets under the seven-family mapping (Appendix~\ref{app:panel}). Adding BERN2 \citep{sung2022bern2} yields a separately merged pool for PAVER-Hybrid (Section~\ref{sec:paver}), where BERN2-only candidates receive zero LLM votes (Appendix~\ref{app:bern2}).

\subsection{Training and Inference Settings}
\label{sec:settings}
\paragraph{Structured scorers.}
PAVER-base uses scikit-learn's \texttt{HistGradient\allowbreak Boosting\allowbreak Classifier} with early stopping, while PAVER-logistic applies standardized L2-regularized logistic regression. Both one-hot encode entity types, and all controls share their corresponding learner settings (full hyperparameters in Appendix~\ref{app:encoders}).

\paragraph{Full PAVER.}
Full PAVER blends a character-level surface XGBoost model with metadata tree models, weighting components by validation AUROC. Matched Full PAVER (train) fits both components on training rows only, whereas refitted Full PAVER retrains them on training plus validation rows (Table~\ref{tab:contextual}, Appendix~\ref{app:encoders}).

\paragraph{Contextual verifiers.}
Each encoder is fine-tuned for one epoch on the training rows as a binary sequence-pair classifier pairing candidate surface and type with a gold-free $\pm$60-character local context window (truncated to 128 tokens), with validation-selected thresholds. Window matching rules, checkpoints, optimizer settings, controlled encoder variants, and supervised token NER details appear in Appendices~\ref{app:encoders} and~\ref{app:ctx_controls}.

\paragraph{Scoring cost.}
All five scorers are benchmarked on the same two-thread CPU machine, excluding candidate generation. Encoder timings cover tokenization and forward passes, while PAVER-base and Full PAVER start from precomputed base features and include feature assembly (plus surface and extended-feature transforms for Full PAVER). Appendix Table~\ref{tab:timing} details batching, load times, and artifact sizes.
\section{Evaluation Metrics}
\label{sec:metrics}
\paragraph{Fixed-budget yield.}
Our primary outcome is the number of corpus-compatible rows among the top $B$ candidates, reported alongside false positives, precision, and multiset-capped gold recovery. Tied raw-agreement rows are ordered uniformly at random, yielding fractional expected counts when $B$ splits a vote level.

\paragraph{Validation-selected queues.}
For a target precision $\pi$ (P95, P90, and P85 for $\pi \in \{0.95, 0.90, 0.85\}$), we freeze on validation the lowest score $\tau$ whose complete tie-inclusive queue $\{i:\hat{p}_i\geq\tau\}$ reaches $\pi$, or return an empty queue if none qualifies. On the test fold, we report queue size, false positives, and empirical precision.

\paragraph{Ranking and probability quality.}
AUROC and AUPRC summarize full-pool ranking, while Brier score and expected calibration error (ECE, 10 equal-width bins) measure probability calibration.

\paragraph{Recovery.}
Candidate recall ($R_{\mathrm{cand}}$) divides selected positive rows by all positive rows in the pool. Corpus recall ($R_{\mathrm{corpus}}$) divides multiset-capped gold recovery (Section~\ref{sec:matching}) by all test gold mentions $|G|$, and the source ceiling denotes pre-scoring multiset coverage. For comparison, $\mathrm{TP}/|G|$ reports uncapped positive rows over $|G|$, while exact-span evaluation on the pre-aligned pool measures occurrence-level precision, recall (over $|G|$), and F1.

\paragraph{Uncertainty.}
Primary 95\% confidence intervals quantify test-sample uncertainty via 2{,}000 dataset-stratified bootstrap resamples of test documents, keeping each document's rows together and sharing resamples over fixed predictions for paired comparisons. Complementing this, ten-split refitting captures training variance across splits for structured scorers (Appendix~\ref{app:robustness}). Tie-breaking formulas, threshold-selection details, and test denominators appear in Appendix~\ref{app:budget}.

\section{Results}
\label{sec:results}
\subsection{Fixed-Budget Review Yield}
\label{sec:budget}
PAVER-base delivers substantially higher review yield at matched curator budgets (Table~\ref{tab:budget}). At $B{=}1{,}275$ (matching agreement-of-four without splitting a vote level), it surfaces 1{,}207 corpus-compatible rows versus 1{,}015 for voting (+192.0 positives), cutting false positives by 74\% (68 vs.\ 260) and lifting multiset-capped gold recovery from 1{,}014 to 1{,}204.

These gains persist across capacities and outside the unanimous core. Across eight budgets ($B{=}100$--$3{,}000$), PAVER-base leads raw agreement at every point (95\% CIs exclude zero at seven of eight budgets and all $B \geq 500$), peaking at $B{=}2{,}000$ with +287.4 positive rows and +270.5 multiset-capped gold mentions (Appendix~\ref{app:budget}). Removing all 293 unanimous rows ($k{=}8$) leaves 3{,}573 candidates, where unchanged PAVER-base surfaces 941 positives in the top 1{,}000 versus 747.1 for agreement ranking (+193.9), cutting false positives by 77\% (59 vs.\ 252.9) and lifting capped recovery to 940.

\begin{table}[t]
\centering
\footnotesize
\setlength{\tabcolsep}{1.8pt}
\begin{tabular}{@{}llrrr@{}}
\toprule
Pool, budget & Ranking & TP/FP & Prec. & Cap. \\
\midrule
All test rows & Agree $\geq 4$ & 1{,}015/260 & 0.796 & 1{,}014 \\
(3{,}866), $B{=}1{,}275$ & PAVER-base & \textbf{1{,}207/68} & \textbf{0.947} & \textbf{1{,}204} \\
\multicolumn{2}{@{}l}{\scriptsize\emph{Paired $\Delta$TP [95\% CI]}} & \multicolumn{3}{r@{}}{\scriptsize +192.0 [151.4, 228.5]} \\
\multicolumn{2}{@{}l}{\scriptsize\emph{Paired $\Delta$Cap.\ [95\% CI]}} & \multicolumn{3}{r@{}}{\scriptsize +190.0 [150.2, 226.4]} \\
\midrule
Non-unanimous & Raw agree.$^{\dagger}$ & 747.1/252.9 & 0.747 & 747.1 \\
(3{,}573), $B{=}1{,}000$ & PAVER-base & \textbf{941/59} & \textbf{0.941} & \textbf{940} \\
\multicolumn{2}{@{}l}{\scriptsize\emph{Paired $\Delta$TP [95\% CI]}} & \multicolumn{3}{r@{}}{\scriptsize +193.9 [155.3, 230.9]} \\
\multicolumn{2}{@{}l}{\scriptsize\emph{Paired $\Delta$Cap.\ [95\% CI]}} & \multicolumn{3}{r@{}}{\scriptsize +192.9 [154.7, 230.0]} \\
\bottomrule
\end{tabular}
\caption{Fixed-budget yield and multiset-capped gold recovery (Cap.) on the seed-42 test fold. TP counts normalized-text-and-type-positive candidate rows, and Cap.\ caps credit by each key's gold multiplicity. $B{=}1{,}275$ matches the agreement-$\geq 4$ queue without splitting a vote level. The non-unanimous comparison removes all 293 rows with eight-model support without refitting. Paired differences ($\Delta$) and 95\% confidence intervals use 2{,}000 dataset-stratified document bootstrap resamples. $^{\dagger}$Expected counts under uniform random tie-breaking within vote levels (Appendix~\ref{app:budget}).}
\label{tab:budget}
\end{table}

\subsection{Panel and Candidate Evidence}
\label{sec:strongbaselines}
Combining panel support with candidate metadata yields substantial ranking and calibration gains over voting rules, probabilistic aggregators, and zero-shot LLM verification (Table~\ref{tab:risk}). PAVER-base reaches 0.910 AUROC, beating raw agreement (+0.157), Dawid--Skene EM (+0.194), weighted-vote Naive Bayes (+0.058), zero-shot Jev (+0.059), and single-evidence controls (0.861--0.865), with all paired 95\% CIs excluding zero (Appendices~\ref{app:ctx_controls} and~\ref{app:featabl}). It also delivers the sharpest calibration in Table~\ref{tab:risk} (Brier 0.119, ECE 0.032), nearly halving vote-pattern logistic's error and cutting raw agreement's more than fivefold. Pairing agreement with mention morphology already reaches 0.909 AUROC, while the remaining features sharpen the high-confidence tail and lift P95 recall from 0.527 to 0.592 (Appendix~\ref{app:featabl}).

\begin{table*}[t]
\centering
\footnotesize
\begin{tabular}{llrrrrrrrr}
\toprule
Method & Evidence & AUROC & Brier & ECE & Sel. & FP & Test P & R$_{\mathrm{cand}}$ & TP$/|G|$ \\
\midrule
\multicolumn{10}{l}{\emph{Fixed voting rules (no learning, no threshold selection)}}\\
Agreement $\geq$ 2 & votes & -- & -- & -- & 2{,}587 & 797 & 0.692 & 0.843 & 0.745 \\
Agreement $\geq$ 4 & votes & -- & -- & -- & 1{,}275 & 260 & 0.796 & 0.478 & 0.422 \\
Unanimous ($k{=}8$) & votes & -- & -- & -- & 293 & 14 & 0.952 & 0.131 & 0.116 \\
Closed model $\geq 1$ & votes & -- & -- & -- & 2{,}743 & 743 & 0.729 & 0.942 & 0.832 \\
\midrule
\multicolumn{10}{l}{\emph{Scorers with a validation-frozen tie-aware P95 threshold (empty queue: no validation threshold reaches 0.95)}}\\
Raw agreement ($k/8$) & $k$ & 0.753 & 0.237 & 0.177 & 0 & 0 & -- & 0.000 & 0.000 \\
Agreement-count logistic$^{\ast}$ & $k$ & 0.753 & 0.205 & 0.077 & 0 & 0 & -- & 0.000 & 0.000 \\
Dawid--Skene EM & 8 votes (unsup.) & 0.716 & 0.380 & 0.377 & 0 & 0 & -- & 0.000 & 0.000 \\
Weighted-vote (NB) & 8 provider votes & 0.853 & 0.155 & 0.070 & 0 & 0 & -- & 0.000 & 0.000 \\
Vote-pattern (logistic) & 8 provider votes & 0.864 & 0.148 & 0.059 & 36 & 6 & 0.833 & 0.014 & 0.012 \\
Aggregate agreement (logistic) & 4 agreement & 0.861 & 0.148 & 0.056 & 0 & 0 & -- & 0.000 & 0.000 \\
Non-agreement (GBT) & 15 metadata & 0.865 & 0.151 & 0.043 & 63 & 3 & 0.952 & 0.028 & 0.025 \\
LLM verifier (Jev) & local text & 0.851 & 0.160 & 0.054 & 709 & 39 & 0.945 & 0.315 & 0.279 \\
PAVER-logistic & 19 features & 0.891 & 0.135 & 0.037 & 1{,}229 & 85 & 0.931 & 0.539 & 0.476 \\
\textbf{PAVER-base (GBT)} & 19 features & \textbf{0.910} & \textbf{0.119} & \textbf{0.032} & \textbf{1{,}340} & 82 & 0.939 & \textbf{0.592} & \textbf{0.523} \\
\bottomrule
\end{tabular}
\caption{Test results on 3{,}866 rows, including 2{,}124 positives. All non-fixed scorers use validation-frozen, tie-aware P95 thresholds. Supervised scorers fit on training rows, while Dawid--Skene EM is unsupervised and Jev is zero-shot. Test P is empirical. $R_{\mathrm{cand}}$ divides selected positives by 2{,}124. $\mathrm{TP}/|G|$ divides them by 2{,}404 gold mentions without multiset capping. PAVER-base's multiset $R_{\mathrm{corpus}}$ is 0.522. $^{\ast}$Logistic calibration fits a sigmoid to standardized vote counts. Isotonic calibration also yields no feasible P95 threshold. Full controls and P90/P85 operating points are in Appendix~\ref{app:featabl}.}
\label{tab:risk}
\end{table*}

At the validation-frozen P95 threshold, this tighter calibration expands the queue 4.6$\times$ over fixed unanimity (1{,}340 vs.\ 293 rows), recovering 1{,}258 positives at 0.939 precision ($R_{\mathrm{cand}}{=}0.592$) versus 279 at 0.952. Count-only scorers, Dawid--Skene EM, and Naive Bayes return empty P95 queues because the highest-precision validation vote block ($k{=}8$) reaches only 0.943, while vote-pattern logistic selects 36 rows and Jev recovers 670 positives. Rather than loosening a vote cutoff, PAVER-base reshapes the queue bidirectionally: 83\% of selected rows (1{,}108/1{,}340) are non-unanimous, including 630 rows supported by at most three models at 0.921 precision, while 61 deferred unanimous rows remove 9 of 14 unanimous false positives. The advantage holds at looser targets, where PAVER-base reaches 0.795 $R_{\mathrm{cand}}$ at P90 and 0.874 at P85, well ahead of raw agreement (0.212, 0.378), vote-pattern logistic (0.457, 0.787), and Jev (0.565, 0.708, Appendix~\ref{app:featabl}).

\subsection{Contextual Verifiers and Scoring Cost}
\label{sec:contextual}
\paragraph{Complementarity across corpora.}
Structured panel evidence and contextual verification excel in complementary regimes (Table~\ref{tab:contextual}). Overall, BiomedBERT and ModernBERT-bio exceed PAVER-base by +0.023 and +0.022 AUROC, driven by abstract-level BC5CDR (74\% of test rows). Across the three sentence-level corpora, PAVER-base outperforms BiomedBERT by +0.088 AUROC and matched Full PAVER leads by +0.099, with all paired 95\% CIs excluding zero (Appendix~\ref{app:ctx_controls}). Reflecting this split, PAVER-base correlates less strongly with BiomedBERT than the two encoders correlate with each other (Spearman $\rho{=}0.75$ vs.\ $0.90$). Equal-weight fusion with BiomedBERT lifts AUROC from 0.933 to 0.949 and cuts $B{=}1{,}340$ false positives by 56\% (54 to 24), while matched train-only Full PAVER fusion reaches 0.953 and cuts false positives by 63\% to 20. BioBERT fusion likewise rises from 0.911 to 0.938.

\paragraph{Controlled panel-signal ablations.}
Three controls confirm that these gains stem from panel-aware signal rather than generic ensembling, with all paired 95\% CIs excluding zero (Appendix~\ref{app:ctx_controls}). Serializing panel votes and metadata into BiomedBERT adds +0.016 AUROC. Five-fold out-of-fold GBT stacking with BiomedBERT reaches 0.957 AUROC, improving over BiomedBERT alone (+0.022) and dual-encoder BiomedBERT+ModernBERT-bio averaging (0.942, +0.014), while even parameter-free PAVER-base+BiomedBERT averaging beats dual-encoder averaging (+0.009). On the pre-aligned pool, panel evidence also complements a supervised BiomedBERT token NER verifier: averaging it with exact-span PAVER-base raises exact-span AUROC from 0.953--0.955 to 0.962--0.964 and halves $B{=}1{,}340$ false positives from 41--47 to 18--24.

\begin{table}[t]
\centering
\footnotesize
\setlength{\tabcolsep}{1.5pt}
\begin{tabular}{@{}lcccc@{}}
\toprule
Scorer & AUROC & 95\% CI & AUPRC & TP/FP \\
\midrule
\multicolumn{5}{l}{\emph{Standalone scorers}} \\
Full PAVER (train) & 0.929 & [.914, .945] & 0.945 & 1{,}293/47 \\
Full PAVER$^{\dagger}$ & 0.934 & [.919, .948] & 0.949 & 1{,}288/52 \\
PAVER-base & 0.910 & [.892, .927] & 0.923 & 1{,}258/82 \\
BioBERT & 0.911 & [.897, .924] & 0.931 & 1{,}291/49 \\
BiomedBERT & 0.933 & [.922, .945] & 0.945 & 1{,}286/54 \\
ModernBERT-bio & 0.932 & [.921, .943] & 0.947 & 1{,}295/45 \\
\midrule
\multicolumn{5}{l}{\emph{Equal-weight fusion (archived encoders)}} \\
Base + BioBERT & 0.938 & [.926, .948] & 0.952 & 1{,}297/43 \\
Base + BiomedBERT & 0.949 & [.940, .958] & 0.961 & 1{,}316/24 \\
Full + BiomedBERT & \textbf{0.953} & [.944, .962] & \textbf{0.965} & \textbf{1{,}320/20} \\
\bottomrule
\end{tabular}
\caption{Ranking and top-1{,}340 yield on the 3{,}866 test rows. Full PAVER (train) and all other standalone scorers fit on the 11{,}182 training rows, while Full PAVER$^{\dagger}$ refits on 14{,}946 training and validation rows (Section~\ref{sec:settings}). Fusion averages PAVER-base (Base) or matched train-only Full PAVER (Full) with the named archived encoder. The common budget equals PAVER-base's P95 queue size. Intervals use 2{,}000 paired document resamples with fixed predictions. Controlled encoder runs and stacking comparisons are in Appendix~\ref{app:ctx_controls}.}
\label{tab:contextual}
\end{table}

\paragraph{Standalone accuracy and CPU speed.}
Trained on the same 11{,}182 rows, standalone Full PAVER reaches 0.929 AUROC (0.934 refitted), beating PAVER-base and BioBERT while statistically matching BiomedBERT and ModernBERT-bio with comparable top-1{,}340 yield (1{,}293/47 vs.\ 1{,}286/54, paired CIs in Appendix~\ref{app:encoders}). Both PAVER scorers run in under half a second on CPU: scoring all 3{,}866 test rows from precomputed base features takes 0.471\,s for Full PAVER and 0.043\,s for PAVER-base, versus 195.1--244.0\,s across the three encoders (414--518$\times$ and 4{,}565--5{,}711$\times$ faster, Appendix Table~\ref{tab:timing}).

\subsection{Candidate Sources, Coverage, and Occurrence Alignment}
\label{sec:cheap_panel}
\paragraph{Panel breadth and smaller sources.}
Pooling an eight-model panel primarily expands recoverable coverage and large-budget yield. Under multiset accounting, the Full-8 pool covers 0.856 of corpus gold mentions versus 0.655 for Claude alone, surfacing 1{,}739 positive rows at $B{=}2{,}000$ where Claude caps out at 1{,}577 (Appendix~\ref{app:panel}). Within this pool, PAVER-base does not rely on any single generator: under the seven-family mapping, leave-one-model-out AUROC stays within 0.901--0.915, and a local six-model open-weight panel reaches 0.900 AUROC on its own pool. Meanwhile, PAVER-base's candidate features preserve strong top-of-queue ranking on smaller sources, placing 1{,}258 positive rows in the top 1{,}340 reviews even on Claude's candidates alone.

\label{sec:bern2}
\paragraph{Hybrid sourcing with BERN2.}
PAVER extends cleanly beyond LLM panels to dedicated biomedical extractors. Adding BERN2 lifts the additive source ceiling to 0.901, and on the merged Hybrid pool (ceiling 0.894), PAVER-Hybrid reaches 0.935 AUROC while jointly ranking LLM candidates alongside zero-LLM-vote BERN2 outputs. This workflow lifts multiset corpus recall by 18.7 percentage points (0.522 to 0.709) and expands P95 yield by 36\% (1{,}716 vs.\ 1{,}258 positive rows) at 0.929 empirical precision (Appendix~\ref{app:bern2}).

\paragraph{Occurrence-level exact-span evaluation.}
Gold-free pre-scoring occurrence alignment (Section~\ref{sec:candmaster}) raises exact-span reachability from 15.8\% to 86.3\% (2{,}074 of 2{,}404 test gold spans) without degrading normalized yield, overcoming the localization bottleneck of post-hoc realignment on noisy LLM offsets. On this aligned pool (Table~\ref{tab:span_align_main}), exact-span PAVER-base reaches 0.916 AUROC and gains +180.4 exact spans over raw agreement at $B{=}1{,}340$ (95\% CIs exclude zero across $B{=}500$--$2{,}000$), with normalized supervision tracking closely. At the unanimous budget ($B{=}226$), PAVER-base matches unanimity (219 vs.\ 212 spans) yet scales nearly sixfold at P95 to 1{,}260 exact spans at 0.935 precision and 0.672 F1 (multi-budget CIs and post-hoc checks in Appendix~\ref{app:span}).

\begin{table}[t]
\centering
\footnotesize
\setlength{\tabcolsep}{2.2pt}
\begin{tabular}{@{}lrrrr@{}}
\toprule
Scorer (aligned pool) & AUROC & TP@1{,}340 & P@95 & R@95 \\
\midrule
Unanimous ($k{=}8$)$^{\ast}$ & -- & -- & 0.938 & 0.088 \\
Raw agreement & 0.774 & 1{,}072.6 & -- & 0.000 \\
Vote-pattern (log.) & 0.879 & 1{,}197.8 & 0.786 & 0.009 \\
PAVER-base (norm) & 0.914 & 1{,}252 & 0.952 & 0.406 \\
\textbf{PAVER-base (exact)} & \textbf{0.916} & \textbf{1{,}253} & 0.935 & \textbf{0.524} \\
\bottomrule
\end{tabular}
\caption{Occurrence-level exact-span evaluation on the 3{,}894-row pre-aligned test pool (2{,}074 reachable of 2{,}404 gold spans). PAVER-base (norm) and (exact) fit on normalized-text and exact-span labels, respectively. P@95 and R@95 report exact-span precision and corpus recall ($\div 2{,}404$) under tie-aware P95 thresholds. $^{\ast}$Fixed voting rule selecting 226 rows (212 exact spans). Full multi-budget exact-span results are in Appendix~\ref{app:span}.}
\label{tab:span_align_main}
\end{table}

\subsection{Robustness and Dataset Transfer}
\label{sec:robustness}
\paragraph{Repeated splits.}
PAVER-base's ranking and queue-reliability gains hold across ten document-level splits (Appendix~\ref{app:robustness}). It reaches $0.907\pm0.010$ AUROC versus $0.742\pm0.010$ for raw agreement and sustains $0.944\pm0.013$ empirical precision at P95. Under the same selection rule, it delivers higher and more stable candidate recall than the non-agreement GBT ($0.565\pm0.064$ vs.\ $0.372\pm0.144$, less than half the standard deviation) and produces a non-empty P95 queue on all 10 splits versus 3 of 10 for raw agreement.

\paragraph{Label sensitivity and per-dataset checks.}
Refitting PAVER-base on exact-surface-and-type labels preserves ranking quality (0.912 vs.\ 0.910 AUROC, Appendix~\ref{app:keying}). Per corpus, PAVER-base beats raw agreement on every dataset (0.850--0.914 vs.\ 0.755--0.809). On the 221 parent-article-disjoint test documents (3{,}351 rows), all main findings persist: PAVER-base holds at 0.910 AUROC, BiomedBERT fusion reaches 0.955, and stacking reaches 0.962. On the article-disjoint sentence-level slice, PAVER-base and matched Full PAVER retain +0.097 and +0.109 AUROC leads over BiomedBERT, with 95\% CIs excluding zero (Appendix~\ref{app:ctx_controls}).

\label{sec:lodo_failure}
\paragraph{Dataset transfer.}
Panel-derived ranking generalizes to held-out corpora without target labels (both transfer protocols in Appendix~\ref{app:lodo_fail}). In nested LODO, PAVER-base beats raw agreement on all four held-out corpora, raising macro AUROC from 0.791 to 0.851 (0.856 for PAVER-logistic) at 0.910 macro precision. On unseen CHEMDNER, unchanged PAVER-base reaches 0.933 AUROC versus 0.764 for agreement, selecting 1{,}588 rows at 0.874 precision. Under the unified five-target protocol, PAVER-base reaches 0.869 macro AUROC, beating raw agreement on every target (+0.083 macro gain, 95\% CI excludes zero) and exceeding BioBERT, BiomedBERT, and ModernBERT-bio (0.633--0.701) by 0.17--0.24 macro AUROC. Fine-tuned encoders drop sharply when held-out corpora introduce unseen entity types (0.408--0.591 on BC5CDR and JNLPBA) and recover only when target types overlap training (0.925 for BiomedBERT on CHEMDNER vs.\ 0.933 for PAVER-base).
\section{Discussion}\label{sec:discussion}
\paragraph{Agreement as verification evidence.}
A model panel provides both candidate coverage and structured cues for review ordering. Combining panel support with candidate metadata lets PAVER-base surface valid minority candidates where models disagree while deferring shared consensus errors (Appendix~\ref{app:audit}). With pre-scoring occurrence alignment, this signal extends from key-level triage to exact-span review at nearly sixfold the scale of unanimity.

\paragraph{Structured and contextual verification.}
Panel features and local-text encoders capture complementary regimes: encoders lead on abstract-level BC5CDR, whereas PAVER-base and matched Full PAVER lead on the three sentence-level corpora. Metadata serialization, five-fold stacking, dual-encoder averaging, and supervised token NER fusion confirm that these gains reflect panel-aware signal rather than generic ensembling. Preserving extraction metadata therefore supports both fast standalone scoring (Full PAVER) and stronger hybrid verification.

\paragraph{Source expansion and transfer.}
Decoupling sourcing from scoring lets PAVER-Hybrid integrate external extractors like BERN2, ranking zero-LLM-vote candidates to expand recall. Across five held-out corpora, panel-derived ranking transfers without target labels and avoids the sharp drop fine-tuned encoders experience on unseen entity types.
\section{Conclusion}
PAVER shows that multi-LLM support and gold-free candidate metadata offer strong verification evidence for biomedical review prioritization. Across five corpora, PAVER-base outperforms voting, probabilistic aggregators, and zero-shot LLM verification at matched budgets, beyond unanimity, and under exact-span alignment. This structured signal complements contextual encoders, cutting top-budget false positives by 56--63\% when fused with BiomedBERT, while train-only Full PAVER matches BiomedBERT with 414--518$\times$ lower CPU latency than the three encoders from precomputed base features. Decoupling sourcing from scoring further integrates BERN2 and transfers ranking across five held-out corpora, establishing extraction metadata as a lightweight, scalable foundation for human-in-the-loop curation.
\section*{Limitations}
Labels measure compatibility with corpus annotations, and our experiments measure review yield rather than curator time or downstream resource quality. Learned priorities can inherit corpus omissions and convention-specific bias, and errors shared across the panel can remain highly ranked \citep{lan2026evidence}: 90 of 1{,}496 unanimous predictions are false positives under multiset matching, 66 of them auto-suggested boundary mismatches (Appendix~\ref{app:audit}). Recovery is bounded by the candidates generated, CPU latency benchmarks exclude upstream extraction cost, and a new panel, prompt, or corpus may require re-selecting the operating threshold. The full panel includes two closed APIs, though the six open-weight models provide a locally runnable alternative (Section~\ref{sec:cheap_panel}). Sentence-level mirrors lack parent-article identifiers, so documents from one article can cross splits, though our parent-article-disjoint test check confirms all main findings (Section~\ref{sec:robustness}) and LODO and CHEMDNER hold out whole corpora. Prompt sensitivity is evaluated on a three-model open-weight subset (Appendix~\ref{app:promptsens}).
\section*{Ethical Considerations}
The study uses public biomedical NER corpora and introduces no new human-subject data. In curation, an accepted false positive can add an incorrect entry, and a valid low-ranked candidate can go unreviewed within the budget; scores learned from existing corpora can also inherit their omissions and uneven entity coverage. PAVER only ranks candidates for expert review, and target-domain evaluation and inspection of low-priority candidates are advisable before using its scores to allocate review effort. Appendix~\ref{app:repro} describes resource availability.

\paragraph{Use of AI assistants.} We used AI assistants for language editing and for writing code. The authors reviewed all AI-assisted content and take full responsibility for the paper.

\bibliography{custom}

\appendix
\renewcommand{\dbltopfraction}{0.9}
\setcounter{dbltopnumber}{4}
\renewcommand{\textfraction}{0.1}
\renewcommand{\dblfloatpagefraction}{0.9}
\raggedbottom
\setlength{\textfloatsep}{6pt plus 2pt minus 2pt}
\setlength{\floatsep}{6pt plus 2pt minus 2pt}
\setlength{\intextsep}{6pt plus 2pt minus 2pt}
\setlength{\abovecaptionskip}{3pt}
\setlength{\belowcaptionskip}{2pt}

\section{Benchmark Construction, Prompting, and Features}
\label{app:benchmark}
This appendix documents dataset provenance (Appendix~\ref{app:data}), the extraction prompt and panel specifications (Appendix~\ref{app:prompt}), keying and correctness-label sensitivity (Appendix~\ref{app:keying}), and PAVER-base's feature definitions alongside reproducibility details (Appendix~\ref{app:feat_def}).

\paragraph{Appendix roadmap.}
Appendix~\ref{app:encoders} details scorer hyperparameters, Full PAVER architecture, and unified CPU timing. Appendix~\ref{app:ctx_controls} presents per-corpus contextual analyses, controlled panel-signal ablations, supervised token NER verification, and the parent-article-disjoint check. Appendix~\ref{app:budget} covers fixed-budget and statistical protocols alongside baseline controls and multi-target operating points. Appendix~\ref{app:span} specifies pre-scoring occurrence alignment and exact-span evaluation. Appendix~\ref{app:panel} reports seven-family panel composition and BERN2 hybrid scoring. Appendix~\ref{app:robustness} reports repeated-split robustness and cross-dataset transfer. Appendix~\ref{app:audit} provides unanimous error auditing and prompt-sensitivity checks.

\subsection{Dataset Provenance and Sampling}
\label{app:data}
Table~\ref{tab:provenance} records the Hugging Face source mirror, upstream split, record unit, and sample SHA-256 digest prefix for each 500-document sample drawn with Python's \texttt{random.Random(42)}. The NCBI Disease mirror hosts each official split as a separate repository whose sole internal split is named \texttt{train}, and our sample draws from the repository containing the official test split. Upstream splits define only the sampling pool. The primary scorer benchmark uses the separate dataset-stratified 60/20/20 document-level split of the 1{,}747 main-dataset documents carrying at least one candidate row (Table~\ref{tab:datasets}): 1{,}048 training, 349 validation, and 350 test documents (BC5CDR 300/100/100, NCBI Disease 235/78/79, BC2GM 226/75/76, and JNLPBA 287/96/95).

\begin{table*}[!htbp]
\centering
\footnotesize
\setlength{\tabcolsep}{3pt}
\begin{tabular}{@{}llllc@{}}
\toprule
Dataset & Hugging Face mirror (configuration) & Split & Unit & Sample SHA-256 (prefix) \\
\midrule
BC5CDR & \texttt{aakanksha19/cdr\_bigbio\_processed} & test & abstract (BigBio KB) & \texttt{d7e7c9ea730585ae} \\
NCBI Disease & \texttt{clinicalnlplab/NCBI\_disease\_test} & test & sentence & \texttt{3c8ff6591cbdcb16} \\
BC2GM & \texttt{spyysalo/bc2gm\_corpus} (\texttt{bc2gm\_corpus}) & test & sentence & \texttt{7fad0792429c711a} \\
JNLPBA & \texttt{siddharthtumre/Revised-JNLPBA} & test & sentence & \texttt{7ea7a1b6c776556c} \\
CHEMDNER & \texttt{kjappelbaum/chemnlp-chemdner} & train & sentence & \texttt{aee170f1aab1bc3b} \\
\bottomrule
\end{tabular}
\caption{Sampling provenance for the five biomedical NER corpora (500 documents sampled per corpus with seed 42). The CHEMDNER mirror exposes only a training split and is reserved strictly for transfer. Sentence-level mirrors omit parent-article identifiers, which we audit via upstream corpus IDs in Appendix~\ref{app:ctx_leakage}.}
\label{tab:provenance}
\end{table*}

\subsection{Extraction Prompt and Panel Specifications}
\label{app:prompt}
All eight models process all 2{,}500 documents (20{,}000 model-document calls) using the single zero-shot \texttt{ner\_\allowbreak{}extraction\_\allowbreak{}v1} template in Figure~\ref{fig:prompt}, substituting only \texttt{\{dataset\}}, \texttt{\{allowed\_types\}}, and \texttt{\{text\}}. Allowed types are chemical and disease (BC5CDR), disease (NCBI Disease), gene (BC2GM), protein, DNA, RNA, cell\_line, and cell\_type (JNLPBA), and chemical (CHEMDNER). The template enforces explicit exclusion rules (rules 2, 3, and 7--9 in Figure~\ref{fig:prompt}), dropping out-of-schema types, inferred non-literal mentions, ontology or normalization identifiers, relations and events, and exact duplicates. Separate prompt variants tested for sensitivity appear in Appendix~\ref{app:promptsens}.

\paragraph{Decoding and serving settings.}
Requests use temperature 0 (omitted for providers that disallow it), a 90-second timeout, and up to three retries. Output token budgets are 16{,}384 (reasoning effort ``none'') for GPT-5.5, 8{,}192 for Claude Opus 4.7, Llama 3.3 70B, Qwen3-30B-A3B-Instruct, and DeepSeek-R1 32B, and 4{,}096 for the guided-decoding models. On BC5CDR, 498 of 500 Claude Opus 4.7 requests used a 2{,}048-token cap, and the 65 unparsable responses yield zero predictions under our no-repair protocol. Llama 3.3 70B and DeepSeek-R1 32B run locally through Ollama, while the remaining four open-weight models run through local OpenAI-compatible endpoints, with MiniMax-M2, Mistral-Small 3.2 24B, and Phi-4 using vLLM guided JSON decoding \citep{kwon2023vllm} over the required schema fields (\texttt{text}, \texttt{type}, \texttt{supporting\_span}, and integer or null \texttt{start}/\texttt{end} offsets, with $(0,0)$ parsed as missing). Table~\ref{tab:models} summarizes the eight models and their standalone extraction performance.

\begin{figure*}[!htbp]
\centering
\begin{minipage}{0.97\textwidth}
\scriptsize
\begin{verbatim}
You are a careful biomedical named entity recognition assistant.

Your job: extract every biomedical named entity that is *explicitly* mentioned in the input text
below, of the entity types allowed for the dataset {dataset}, and return them as strict JSON.

Allowed entity types for {dataset}:
{allowed_types}

Strict rules:
1. Output **JSON only**. No markdown fences, no commentary, no explanation, no leading or trailing
   text.
2. Use **only** the allowed entity types listed above. If an entity does not fit one of these
   types, drop it.
3. Every entity must be supported word-for-word by the input text. Do not infer entities that are
   not explicitly written.
4. Copy the entity's surface form into the "text" field exactly as it appears in the input -- same
   casing, hyphens, parentheses, Greek letters, abbreviations. Do not normalize, lemmatize, or
   expand abbreviations in this field.
5. Copy a literal substring of the input into "supporting_span". The supporting span must contain
   the entity text and may extend a few words on either side to give local context (<= 200
   characters). Do not invent or paraphrase.
6. If you are confident in the character offsets of the entity in the input, fill `start`
   (inclusive) and `end` (exclusive) such that input_text[start:end] == text. If you are not
   confident, use `null` for both `start` and `end`.
7. Do not output ontology IDs, MeSH IDs, UMLS CUIs, gene IDs, or any normalization fields.
8. Do not output relations or events.
9. Do not output duplicates: an entity is a duplicate if it has the same `text`, `type`, `start`,
   and `end` as one already emitted.
10. If no entity of the allowed types is mentioned, return `{"entities": []}`.

Output schema (return exactly this shape):
{
  "entities": [
    {
      "text": "exact entity surface form copied from the input",
      "type": "one of the allowed entity types",
      "supporting_span": "exact substring of the input that contains and supports the entity",
      "start": 0,
      "end": 10
    }
  ]
}

Examples for `start` / `end`:
- If the input contains the substring "Naloxone" starting at character 0, use `"start": 0, "end":
  8`.
- If you cannot reliably count characters, use `"start": null, "end": null`. The supporting_span
  will still be used to locate the mention.

Input text (dataset = {dataset}):
\"\"\"
{text}
\"\"\"

Now produce the JSON object. Output JSON only.
\end{verbatim}
\end{minipage}
\caption{The shared \texttt{ner\_extraction\_v1} zero-shot extraction template used by all eight models. Long lines are wrapped for display, with \texttt{--} and \texttt{<=} denoting the Unicode em dash and $\leq$ symbol in the original template.}
\label{fig:prompt}
\end{figure*}

\begin{table*}[!htbp]
\centering
\footnotesize
\setlength{\tabcolsep}{4pt}
\begin{tabular}{@{}lllrrr@{}}
\toprule
Model & Access & Architecture and size & P & R & F1 \\
\midrule
GPT-5.5 & Closed API & frontier, undisclosed & 0.788 & 0.812 & 0.800 \\
Claude Opus 4.7 & Closed API & frontier, undisclosed & 0.827 & 0.629 & 0.715 \\
MiniMax-M2 & Local & open-weight MoE, 230B/10B active & 0.665 & 0.433 & 0.525 \\
Mistral-Small 3.2 24B & Local & open-weight dense, 24B & 0.659 & 0.386 & 0.487 \\
Qwen3-30B-A3B-Instruct & Local & open-weight MoE, 30.5B/3.3B active, FP8 & 0.612 & 0.361 & 0.454 \\
DeepSeek-R1 32B & Local & open-weight reasoning, 32B & 0.743 & 0.319 & 0.446 \\
Phi-4 & Local & open-weight dense, 14B & 0.666 & 0.307 & 0.420 \\
Llama 3.3 70B & Local & open-weight dense, 70B & 0.731 & 0.283 & 0.408 \\
\bottomrule
\end{tabular}
\caption{Eight-model extraction panel specifications and standalone micro-averaged normalized mention P, R, and F1 across all 2{,}000 sampled main-dataset documents (excluding CHEMDNER).}
\label{tab:models}
\label{tab:single}
\end{table*}

\subsection{Keying Details and Label Sensitivity}
\label{app:keying}
Specifically, text normalization applies Unicode NFKC before Greek-letter expansion, dash unification, lowercasing, whitespace collapsing, and boundary punctuation stripping (Section~\ref{sec:candmaster}). Across the four main datasets, the 18{,}812 output-order candidate rows span 12{,}123 distinct \texttt{(doc, type, normalized\_\allowbreak{}text)} keys, with roughly one row in three occupying a second or later slot. Boundary and granularity variants such as \emph{IL-2} and \emph{IL-2 receptor} normalize to distinct keys and remain separate candidates.

Table~\ref{tab:keying_app} tests correctness-label sensitivity on the same 3{,}866 seed-42 test rows and gold-free features, refitting PAVER-base and re-selecting its tie-aware validation-P95 threshold for each label definition. Exact-surface labeling closely tracks the canonical normalized-text setting (0.912 vs.\ 0.910 AUROC), whereas scoring exact-span labels directly on raw output-order rows suffers from noisy LLM offsets (only 0.158 of test gold mentions reachable), motivating our gold-free pre-scoring occurrence alignment in Appendix~\ref{app:span}.

\begin{table*}[!htbp]
\centering
\footnotesize
\begin{tabular}{@{}lrrrrrrrr@{}}
\toprule
Correctness key & Cand. & Prev. & Pos.$/|G|$ & AUROC & P@95 & R$_{\mathrm{cand}}$ & TP$/|G|$ & Sel. (FP) \\
\midrule
Normalized text + type & 3{,}866 & 0.549 & 0.883 & 0.910 & 0.939 & 0.592 & 0.523 & 1{,}340 (82) \\
Exact surface + type & 3{,}866 & 0.548 & 0.882 & 0.912 & 0.937 & 0.605 & 0.534 & 1{,}369 (86) \\
Exact span + type & 3{,}866 & 0.098 & 0.158 & 0.858 & 1.000 & 0.032 & 0.005 & 12 (0) \\
\bottomrule
\end{tabular}
\caption{Correctness-label sensitivity on the seed-42 test fold (3{,}866 output-order rows, 2{,}404 test gold mentions), holding candidate rows and gold-free features fixed while refitting PAVER-base and its tie-aware validation-P95 threshold. Pos.$/|G|$ and TP$/|G|$ divide positive rows and selected positive rows by 2{,}404 without multiset capping (under multiset accounting, the normalized row has ceiling 0.856 and $R_{\mathrm{corpus}}{=}0.522$). Exact-span evaluation after pre-scoring occurrence alignment appears in Appendix~\ref{app:span}.}
\label{tab:keying_app}
\end{table*}

\subsection{Feature Definitions and Reproducibility}
\label{app:feat_def}
Table~\ref{tab:feat_def} defines PAVER-base's 19 gold-free input features summarized in Table~\ref{tab:features}. Entity type counts as one categorical feature (one-hot encoded across eight types), and closed-model votes count GPT-5.5 and Claude Opus 4.7. Per-feature validation permutation importance appears in Figure~\ref{fig:feat_imp} (Appendix~\ref{app:featabl}).

\begin{table*}[!htbp]
\centering
\scriptsize
\begin{tabular}{@{}p{0.23\linewidth}p{0.15\linewidth}p{0.57\linewidth}@{}}
\toprule
Feature & Group & Definition \\
\midrule
\texttt{agreement\_\allowbreak{}count} & Agreement & Number of providers (of 8) supporting this candidate row. \\
\texttt{closed\_\allowbreak{}agreement\_\allowbreak{}count} & Agreement & Number of closed-API providers (GPT-5.5, Claude Opus 4.7) supporting this row. \\
\texttt{open\_\allowbreak{}agreement\_\allowbreak{}count} & Agreement & Number of the six open-weight providers supporting this row. \\
\texttt{model\_\allowbreak{}family\_\allowbreak{}diversity\_\allowbreak{}score} & Agreement & Distinct families among supporting providers (seven families, with the two closed models sharing one). \\
\texttt{mention\_\allowbreak{}length\_\allowbreak{}chars} & Mention & Character length of predicted surface. \\
\texttt{mention\_\allowbreak{}token\_\allowbreak{}count} & Mention & Whitespace-token count of predicted surface. \\
\texttt{mention\_\allowbreak{}occurrences\_\allowbreak{}in\_\allowbreak{}doc} & Mention & Literal occurrences of predicted surface in the source document. \\
\texttt{has\_\allowbreak{}*} indicators (6) & Mention & Dash, slash, parenthesis, digit, Greek letter, or capitalized abbreviation in the surface. \\
\texttt{exact\_\allowbreak{}surface\_\allowbreak{}in\_\allowbreak{}doc} & Surface, offset & 1 if predicted surface is a literal substring of the document. \\
\texttt{normalized\_\allowbreak{}in\_\allowbreak{}doc} & Surface, offset & 1 if normalized surface is a substring of the normalized document. \\
\texttt{offset\_\allowbreak{}available\_\allowbreak{}count} & Surface, offset & Number of providers supplying a numeric offset. \\
\texttt{offset\_\allowbreak{}ambiguity\_\allowbreak{}count} & Surface, offset & Number of distinct $(\text{start},\text{end})$ tuples across providers. \\
\texttt{doc\_\allowbreak{}text\_\allowbreak{}length} & Document & Character length of the source document. \\
\texttt{entity\_\allowbreak{}type} & Entity & Unified eight-type schema, one-hot encoded. \\
\bottomrule
\end{tabular}
\caption{Definitions of PAVER-base's 19 gold-free input features, all computed from source text and panel outputs without gold annotations.}
\label{tab:feat_def}
\end{table*}

\paragraph{Reproducibility and resource availability.}
\label{app:repro}
Code and benchmark artifacts will be released upon acceptance at \texttt{[project repository URL]}. The release will include candidate-level feature and label tables (without source document text), frozen seed-42, repeated-split, and LODO document assignments, sampled document identifiers mapping to the public corpora, the extraction prompt and JSON schema, saved scorer predictions and summary tables, and analysis and training scripts. Raw corpus texts (governed by upstream licenses), raw provider logs, and fine-tuned checkpoints will not be redistributed. Ranking, fixed-budget, threshold, repeated-split, bootstrap, and transfer analyses run directly from the released tables and scripts, while text-dependent feature regeneration, pre-scoring occurrence alignment, and encoder fine-tuning require reconstructing sampled texts from the public corpora via the released identifiers.

\section{Scorer Settings, Full PAVER, and Unified CPU Timing}
\label{app:encoders}
This appendix documents the scorer hyperparameters, Full PAVER architecture (Table~\ref{tab:full_paver_arch}), paired comparisons, and unified CPU scoring benchmarks (Table~\ref{tab:timing}) behind Sections~\ref{sec:settings} and~\ref{sec:contextual}.

\paragraph{Structured scorers.}
PAVER-base fits scikit-learn's \texttt{Hist\allowbreak{}Gradient\allowbreak{}Boosting\allowbreak{}Classifier} with learning rate 0.06, up to 300 iterations, a 10\% early-stopping split (stopping at iteration 231 on seed 42), 31 leaf nodes, and L2 regularization 0.5. PAVER-logistic standardizes inputs and fits L2-regularized logistic regression ($C{=}1$, LBFGS solver). Both models use seed 42 and one-hot encode the eight entity types. All logistic and GBT feature-ablation controls match their corresponding full-feature learner settings.

\paragraph{Contextual verifiers.}
We fine-tune three biomedical encoders with all parameters trainable as binary sequence-pair classifiers (parameter counts include the two-class head): BioBERT (\texttt{dmis-lab/\allowbreak{}biobert-\allowbreak{}base-\allowbreak{}cased-\allowbreak{}v1.1}, 108.3M), BiomedBERT (\texttt{microsoft/\allowbreak{}BiomedNLP-\allowbreak{}BiomedBERT-\allowbreak{}base-\allowbreak{}uncased-\allowbreak{}abstract-\allowbreak{}fulltext}, 109.5M), and ModernBERT-bio (\texttt{almanach/\allowbreak{}ModernBERT-\allowbreak{}bio-\allowbreak{}base}, 149.6M). Segment one is formatted as \texttt{Candidate: \{surface\}; Entity type: \{type\}}. Segment two extracts a gold-free local context window spanning up to 60 characters before and after the first exact surface match in the document, falling back to the first case-insensitive match when needed, shared across identical surfaces within a document and left empty when no match occurs. Pairs are capped at 128 tokens by truncating only segment two. Fine-tuning runs for one epoch on the 11{,}182 training rows using AdamW (learning rate $2\times10^{-5}$, batch size 32, weight decay 0.01, 10\% linear warmup, gradient clipping at 1.0, seed 42), and the final checkpoint is evaluated with batch size 64 and dynamic padding.

\paragraph{Full PAVER architecture and features.}
Full PAVER blends a character-level surface XGBoost model (weight 0.85) with the unweighted average of two metadata tree models (total weight 0.15, giving effective component weights of 0.85, 0.075, and 0.075), with the blend weight selected by validation AUROC (Table~\ref{tab:full_paver_arch}). All three components share 67 numerical features: PAVER-base's 18 numerical inputs plus 49 extended features covering eight per-model votes, five agreement ratios, three offset ratios, three interaction terms, three diversity and density ratios, one vote-pattern frequency, 14 surface-shape indicators, and 12 document-level aggregations. The second panel model adds 53 within-document panel-load features capturing vote-pattern and count frequencies, per-provider document and type counts, and supporting-provider load statistics. Because the surface model includes dataset-name one-hot indicators, Full PAVER serves in-distribution scoring while cross-dataset transfer uses corpus-agnostic PAVER-base and PAVER-logistic. Matched Full PAVER (train) fits all preprocessing (scaling, vote-pattern frequencies, and a 25{,}184-term character TF-IDF vocabulary, yielding 25{,}263 surface-model inputs) and tree components solely on the 11{,}182 training rows, reaching 0.936 validation AUROC. Refitted Full PAVER retrains the same architecture, hyperparameters, and blend weights on all 14{,}946 training and validation rows.

\begin{table*}[!htbp]
\centering
\footnotesize
\setlength{\tabcolsep}{3pt}
\begin{tabular}{@{}lc>{\raggedright\arraybackslash}p{0.34\textwidth}>{\raggedright\arraybackslash}p{0.38\textwidth}@{}}
\toprule
Component & Weight & Hyperparameters (seed 42) & Input features \\
\midrule
Surface XGBoost & 0.850 & 500 trees, depth 5, lr 0.03, row subsample 0.9, col subsample 0.7, min\_child\_weight 5, L1 0.5, L2 5, 128 bins & 67 scaled numerical features (no centering), 8 entity-type and 4 dataset-name one-hot indicators, lowercased word-boundary char 2--5-gram TF-IDF (min\_df 2, $\leq$32{,}000 dims, sublinear TF) \\
Panel LightGBM & 0.075 & 250 trees, 31 leaves, lr 0.05, min\_child\_samples 30 & 67 numerical features and 8 entity-type one-hot indicators \\
Panel XGBoost & 0.075 & 500 trees, depth 8, lr 0.03, row subsample 0.9, col subsample 0.9, min\_child\_weight 8, L1 0.2, L2 3 & 120 numerical features (67 plus 53 within-document panel-load features) and 8 entity-type one-hot indicators \\
\bottomrule
\end{tabular}
\caption{Full PAVER component specification. Matched Full PAVER (train) fits all transforms and trees on the 11{,}182 training rows, while refitted Full PAVER retrains the same configuration on all 14{,}946 training and validation rows.}
\label{tab:full_paver_arch}
\end{table*}

\paragraph{Paired comparisons and fusion.}
All paired intervals and two-sided bootstrap $p$-values ($2\min(P(\Delta\leq0), P(\Delta\geq0))$) use the 2{,}000 paired document resamples in Appendix~\ref{app:budget} against the archived encoder scores in Table~\ref{tab:contextual}. Matched Full PAVER (train) beats PAVER-base by +0.019 [0.011, 0.028] AUROC and archived BioBERT by +0.018 [0.001, 0.037], trails refitted Full PAVER by $-0.004$ [$-0.007$, $-0.002$], and yields 1{,}233/42 TP/FP at $B{=}1{,}275$ (vs.\ 1{,}239/36 for refitted Full PAVER) alongside a tie-aware validation-P95 queue of 1{,}617 rows (1{,}513 TP, 104 FP, 0.936 precision). Against archived BiomedBERT and ModernBERT-bio, paired AUROC differences are $-0.004$ [$-0.022$, 0.013] ($p{=}0.667$) and $-0.003$ [$-0.020$, 0.014] ($p{=}0.739$) for Full PAVER (train), and +0.000 [$-0.016$, 0.016] ($p{=}0.938$) and +0.001 [$-0.014$, 0.017] ($p{=}0.868$) for refitted Full PAVER. BioBERT shows no significant difference from PAVER-base ([$-0.019$, 0.020]), while parameter-free equal-weight fusion lifts BioBERT by +0.027 [0.016, 0.040] over PAVER-base. Against archived BiomedBERT, equal-weight fusion with PAVER-base adds +0.016 [0.009, 0.023] AUROC (to 0.949), and replacing PAVER-base with matched Full PAVER (train) adds a further +0.0040 [0.0010, 0.0076] (to 0.953). At $B{=}1{,}275$, equal-weight fusion with archived BiomedBERT yields 1{,}258/17 TP/FP for PAVER-base and 1{,}261/14 for Full PAVER (train).

\begin{table*}[!htbp]
\centering
\footnotesize
\setlength{\tabcolsep}{3pt}
\begin{adjustbox}{max width=\textwidth}
\begin{tabular}{@{}lrrrrrrl@{}}
\toprule
Scorer & Load (s) & Prep (s) & Score (s) & Total (s) & Rows/s & Reps & Timed scoring step \\
\midrule
PAVER-base & 0.011 & 0.017 & 0.026 & 0.043 & 90{,}483 & 21 & feature assembly, one-hot encoding, GBT inference \\
Full PAVER & 0.090 & 0.054 & 0.417 & 0.471 & 8{,}213 & 21 (5) & 49 extended features, char TF-IDF, panel loads, 3 tree models \\
BiomedBERT & 0.69 & -- & 195.1 & 195.1 & 19.8 & 3 & tokenization ($\approx$1.0\,s) and forward pass \\
BioBERT & 0.38 & -- & 237.3 & 237.3 & 16.3 & 3 & tokenization ($\approx$1.0\,s) and forward pass \\
ModernBERT-bio & 1.58 & -- & 244.0 & 244.0 & 15.8 & 3 & tokenization ($\approx$0.2\,s) and forward pass \\
\bottomrule
\end{tabular}
\end{adjustbox}
\caption{Unified CPU scoring benchmarks across all 3{,}866 test rows on one AMD Ryzen Threadripper PRO 7965WX machine (CPU-only, two OMP/MKL/PyTorch threads), excluding upstream candidate generation. Times are medians across repeated runs (5 repeats for Full PAVER extended-feature preparation). Both PAVER scorers start from precomputed base features built once during candidate-table construction. Total time sums feature preparation (Prep) and inference (Score), yielding speedups of 4{,}565--5{,}711$\times$ for PAVER-base (7{,}622--9{,}534$\times$ scoring-only at 151{,}055 rows/s) and 414--518$\times$ for Full PAVER (468--585$\times$ scoring-only at 9{,}276 rows/s) over the three encoders. Full PAVER timings use the refitted artifact (identical inference graph to Full PAVER (train)). Encoders run batch size 64, maximum length 128, and dynamic padding using pretrained weights with a fresh classification head (identical compute to fine-tuned checkpoints). Stored artifact sizes (file sizes, not peak memory) are 301\,KB for PAVER-base (joblib-compressed, 0.85\,MB uncompressed as loaded for timing) and 1.7\,MB for Full PAVER, versus 433, 438, and 598\,MB of FP32 weights for BioBERT, BiomedBERT, and ModernBERT-bio.}
\label{tab:timing}
\end{table*}

\section{Contextual-Verifier Analyses, Controlled Ablations, and Leakage Check}
\label{app:ctx_controls}
This appendix provides the per-corpus contextual breakdown (Appendix~\ref{app:ctx_granularity}), controlled panel-signal ablations (Appendix~\ref{app:ctx_ablation}), supervised token NER verifier results (Appendix~\ref{app:ctx_ner}), and parent-article-disjoint test check (Appendix~\ref{app:ctx_leakage}) referenced in Sections~\ref{sec:setup}, \ref{sec:contextual}, and~\ref{sec:robustness}.

\subsection{Per-Corpus Granularity and Rank Correlation}
\label{app:ctx_granularity}
In the seed-42 split, abstract-level BC5CDR accounts for 74.5\% of training rows (8{,}336 of 11{,}182) and 74.1\% of test rows (2{,}865 of 3{,}866, 1{,}704 positives), while the three sentence-level corpora together contribute 1{,}001 test rows (420 positives: 183 in NCBI Disease, 257 in BC2GM, and 561 in JNLPBA). Across all four corpora, contextual encoders receive the same $\pm$60-character local window (128-token cap) rather than full abstracts, so abstract-level and sentence-level refer to corpus record granularity.

Table~\ref{tab:ctx_granularity} reports per-corpus AUROC and AUPRC using the archived encoder scores of Table~\ref{tab:contextual}, and Table~\ref{tab:ctx_gran_deltas} gives paired AUROC differences with 95\% confidence intervals. Encoders lead on BC5CDR, whereas PAVER-base and matched Full PAVER (train) outperform BiomedBERT across all three sentence-level corpora (+0.088 [0.060, 0.116] and +0.099 [0.073, 0.126] combined). Equal-weight fusion with BiomedBERT gains +0.052 [0.034, 0.072] over PAVER-base on BC5CDR while matching PAVER-base on the sentence-level corpora ($-0.006$ [$-0.021$, 0.008]).

Rank correlations mirror this regime split. Across all 3{,}866 test rows, PAVER-base correlates less strongly with BiomedBERT (Spearman $\rho{=}0.751$), ModernBERT-bio ($0.747$), and BioBERT ($0.746$) than encoders correlate with one another (BiomedBERT vs.\ ModernBERT-bio $0.905$, BiomedBERT vs.\ BioBERT $0.903$, BioBERT vs.\ ModernBERT-bio $0.885$), while Full PAVER (train) correlates at $0.781$ with BiomedBERT and $0.932$ with PAVER-base. Structured and contextual scores diverge most sharply on the sentence-level corpora, where PAVER-base correlation drops from $0.748$ on BC5CDR to $0.627$ on Sent.-3 against BiomedBERT (and from $0.751$ to $0.613$ against ModernBERT-bio), whereas BiomedBERT remains closely correlated with ModernBERT-bio ($0.896$ on BC5CDR, $0.835$ on Sent.-3) and BioBERT ($0.904$ and $0.738$).

\begin{table*}[!htbp]
\centering
\scriptsize
\setlength{\tabcolsep}{3.5pt}
\begin{tabular}{@{}lrrrrrr@{}}
\toprule
Method & BC5CDR & NCBI Dis. & BC2GM & JNLPBA & Sent.-3 & All \\
 & (2{,}865) & (183) & (257) & (561) & (1{,}001) & (3{,}866) \\
\midrule
\multicolumn{7}{@{}l}{\emph{AUROC}} \\
Raw agreement & 0.755 & 0.809 & 0.758 & 0.805 & 0.794 & 0.753 \\
Vote-pattern logistic & 0.858 & 0.892 & 0.847 & 0.893 & 0.881 & 0.864 \\
PAVER-base & 0.914 & 0.913 & 0.850 & 0.903 & 0.896 & 0.910 \\
Full PAVER (train) & 0.937 & 0.913 & 0.858 & 0.921 & 0.907 & 0.929 \\
Full PAVER (refitted) & 0.941 & 0.918 & 0.866 & 0.923 & 0.911 & 0.934 \\
BioBERT (archived) & 0.948 & 0.758 & 0.674 & 0.735 & 0.734 & 0.911 \\
BiomedBERT (archived) & 0.958 & 0.806 & 0.764 & 0.810 & 0.808 & 0.933 \\
ModernBERT-bio (archived) & 0.957 & 0.803 & 0.813 & 0.790 & 0.804 & 0.932 \\
Base + BiomedBERT (archived) & 0.966 & 0.898 & 0.845 & 0.901 & 0.890 & 0.949 \\
Full (train) + BiomedBERT (archived) & 0.970 & 0.895 & 0.842 & 0.908 & 0.893 & 0.953 \\
GBT + 5-fold OOF BiomedBERT (stack) & 0.969 & 0.886 & 0.867 & 0.915 & 0.901 & 0.957 \\
\midrule
\multicolumn{7}{@{}l}{\emph{AUPRC}} \\
Raw agreement & 0.793 & 0.818 & 0.683 & 0.713 & 0.728 & 0.765 \\
Vote-pattern logistic & 0.880 & 0.880 & 0.768 & 0.841 & 0.826 & 0.865 \\
PAVER-base & 0.936 & 0.917 & 0.750 & 0.879 & 0.863 & 0.923 \\
Full PAVER (train) & 0.960 & 0.904 & 0.782 & 0.893 & 0.868 & 0.945 \\
Full PAVER (refitted) & 0.963 & 0.909 & 0.794 & 0.892 & 0.874 & 0.949 \\
BioBERT (archived) & 0.966 & 0.698 & 0.508 & 0.596 & 0.605 & 0.931 \\
BiomedBERT (archived) & 0.969 & 0.757 & 0.672 & 0.684 & 0.706 & 0.945 \\
ModernBERT-bio (archived) & 0.973 & 0.786 & 0.711 & 0.648 & 0.706 & 0.947 \\
Base + BiomedBERT (archived) & 0.978 & 0.902 & 0.736 & 0.876 & 0.851 & 0.961 \\
Full (train) + BiomedBERT (archived) & 0.981 & 0.879 & 0.743 & 0.873 & 0.845 & 0.965 \\
GBT + 5-fold OOF BiomedBERT (stack) & 0.979 & 0.881 & 0.752 & 0.879 & 0.851 & 0.965 \\
\bottomrule
\end{tabular}
\caption{Per-corpus AUROC and AUPRC on the seed-42 test fold, separating abstract-level BC5CDR from the three sentence-level corpora (Sent.-3). Encoder and equal-weight fusion rows use the archived predictions of Table~\ref{tab:contextual}, and the stacking row uses the five-fold OOF run of Appendix~\ref{app:ctx_ablation} (exact overall AUROC 0.9565).}
\label{tab:ctx_granularity}
\end{table*}

\begin{table*}[!htbp]
\centering
\scriptsize
\setlength{\tabcolsep}{2.2pt}
\begin{adjustbox}{max width=\textwidth}
\begin{tabular}{@{}lcccccc@{}}
\toprule
Paired AUROC contrast & BC5CDR & NCBI Dis. & BC2GM & JNLPBA & Sent.-3 & All \\
\midrule
PAVER-base $-$ BiomedBERT & $-$.044 [$-$.067, $-$.022] & $+$.108 [.050, .168] & $+$.086 [.024, .146] & $+$.094 [.054, .134] & $+$.088 [.060, .116] & $-$.023 [$-$.044, $-$.004] \\
PAVER-base $-$ ModernBERT-bio & $-$.043 [$-$.067, $-$.021] & $+$.110 [.051, .169] & $+$.037 [$-$.032, .109] & $+$.114 [.067, .158] & $+$.091 [.059, .123] & $-$.022 [$-$.043, $-$.003] \\
PAVER-base $-$ BioBERT & $-$.034 [$-$.057, $-$.012] & $+$.156 [.088, .220] & $+$.176 [.093, .271] & $+$.168 [.114, .221] & $+$.162 [.124, .200] & $-$.000 [$-$.020, .019] \\
Full (train) $-$ BiomedBERT & $-$.021 [$-$.041, $-$.002] & $+$.107 [.051, .164] & $+$.094 [.040, .150] & $+$.112 [.076, .149] & $+$.099 [.073, .126] & $-$.004 [$-$.022, .013] \\
Full (train) $-$ ModernBERT-bio & $-$.020 [$-$.039, $-$.003] & $+$.109 [.047, .172] & $+$.046 [$-$.024, .112] & $+$.132 [.090, .174] & $+$.102 [.073, .133] & $-$.003 [$-$.020, .014] \\
Base+Biomed $-$ BiomedBERT & $+$.008 [.002, .015] & $+$.092 [.055, .131] & $+$.082 [.044, .119] & $+$.091 [.068, .113] & $+$.082 [.066, .098] & $+$.016 [.009, .023] \\
Base+Biomed $-$ PAVER-base & $+$.052 [.034, .072] & $-$.015 [$-$.041, .011] & $-$.004 [$-$.032, .024] & $-$.002 [$-$.023, .020] & $-$.006 [$-$.021, .008] & $+$.039 [.025, .054] \\
PAVER-base $-$ Raw agreement & $+$.159 [.132, .186] & $+$.105 [.059, .157] & $+$.092 [.036, .144] & $+$.098 [.064, .132] & $+$.102 [.076, .127] & $+$.157 [.135, .179] \\
\bottomrule
\end{tabular}
\end{adjustbox}
\caption{Paired AUROC differences and 95\% document-bootstrap confidence intervals (2{,}000 resamples) across corpora using archived encoder scores.}
\label{tab:ctx_gran_deltas}
\end{table*}

\subsection{Controlled Panel-Signal Ablations}
\label{app:ctx_ablation}
To verify that fusion gains stem from panel-aware evidence rather than generic ensembling, we run three controlled ablations on the frozen seed-42 split using a unified GPU fine-tuning script (1 epoch, batch size 32, AdamW, learning rate $2\times10^{-5}$, weight decay 0.01, 10\% linear warmup, gradient clipping 1.0, seed 42, inference batch size 64). Each paired contrast compares against the matched within-run encoder baseline trained under the same script.

\paragraph{Input serialization.}
Segment one appends the eight binary provider votes and PAVER-base's 18 numerical features to the candidate header as \texttt{; Votes: \{8-bit string\}; \{name\}=\{value\}; ...}. Both text-only and serialized runs cap total length at 128 tokens, with text-only truncating only segment two and serialized mode applying longest-first truncation across both segments.

\paragraph{Five-fold out-of-fold GBT stacking.}
The 11{,}182 training rows are partitioned into five document-grouped folds stratified by dataset and label (seed 42), keeping every document within one fold. Each fold fine-tunes the encoder and scores its held-out fold to produce out-of-fold probabilities for all training rows. A \texttt{HistGradient\allowbreak{}Boosting\allowbreak{}Classifier} with the same configuration as PAVER-base (up to 300 iterations, learning rate 0.06, 31 leaves, L2 0.5, seed 42) then fits on PAVER-base's 19 features plus the out-of-fold encoder score. Validation and test rows receive probabilities from the full-train encoder, which never sees test labels or scores.

\paragraph{Dual-encoder averaging.}
To test whether two distinct contextual architectures match panel-plus-context fusion, we take the unweighted mean of BiomedBERT and ModernBERT-bio probabilities from the same run and compare it against both unweighted PAVER-base plus BiomedBERT averaging and five-fold stacking.

Table~\ref{tab:ctx_controlled} reports full metrics for BiomedBERT, and Table~\ref{tab:ctx_three_enc} confirms the same pattern across all three encoder backbones. Serializing votes and metadata into BiomedBERT adds +0.016 [0.009, 0.024] AUROC over text-only (+0.037 [0.022, 0.054] over PAVER-base) and halves top-1{,}340 false positives (60 to 29). Five-fold stacking reaches 0.957 AUROC (Brier 0.081, ECE 0.020), beating BiomedBERT alone by +0.022 [0.015, 0.029], dual-encoder averaging by +0.014 [0.007, 0.021], within-run Base+BiomedBERT averaging by +0.005 [0.001, 0.009], and PAVER-base by +0.046 [0.031, 0.063]. Even parameter-free Base+BiomedBERT averaging surpasses dual-encoder averaging by +0.009 [0.003, 0.016] (+0.017 [0.011, 0.024] over BiomedBERT alone, vs.\ +0.008 [0.003, 0.013] for dual-encoder averaging).

\begin{table*}[!htbp]
\centering
\scriptsize
\setlength{\tabcolsep}{2.5pt}
\begin{adjustbox}{max width=\textwidth}
\begin{tabular}{@{}lccccccrrr@{}}
\toprule
Method & AUROC & 95\% CI & AUPRC & Brier & ECE & TP/FP@1{,}340 & \multicolumn{3}{c}{Tie-aware P95 queue} \\
\cmidrule(l){8-10}
 & & & & & & & Sel. & FP & Test P \\
\midrule
PAVER-base & 0.910 & [.892, .927] & 0.923 & 0.119 & 0.032 & 1{,}258/82 & 1{,}340 & 82 & 0.939 \\
BiomedBERT (text-only) & 0.932 & [.920, .943] & 0.941 & 0.113 & 0.069 & 1{,}280/60 & 1{,}297 & 54 & 0.958 \\
BiomedBERT + votes \& metadata & 0.948 & [.939, .957] & 0.959 & 0.092 & 0.034 & 1{,}311/29 & 1{,}628 & 78 & 0.952 \\
\midrule
BiomedBERT (stack run) & 0.935 & [.923, .946] & 0.944 & 0.107 & 0.062 & 1{,}282/58 & 1{,}275 & 54 & 0.958 \\
ModernBERT-bio (stack run) & 0.930 & [.918, .942] & 0.947 & 0.105 & 0.028 & 1{,}293/47 & 1{,}515 & 70 & 0.954 \\
BiomedBERT + ModernBERT-bio avg. & 0.942 & [.932, .952] & 0.955 & 0.097 & 0.024 & 1{,}305/35 & 1{,}532 & 61 & 0.960 \\
PAVER-base + BiomedBERT avg. & 0.952 & [.943, .960] & 0.963 & 0.092 & 0.060 & 1{,}316/24 & 1{,}602 & 60 & 0.963 \\
GBT + 5-fold OOF BiomedBERT (stack) & \textbf{0.957} & [.948, .964] & \textbf{0.965} & \textbf{0.081} & \textbf{0.020} & 1{,}311/29 & \textbf{1{,}722} & 72 & 0.958 \\
\bottomrule
\end{tabular}
\end{adjustbox}
\caption{Controlled panel-signal ablations on the seed-42 test fold (3{,}866 rows). Top block compares text-only BiomedBERT against vote-and-metadata serialization under identical training settings. Bottom block compares dual-encoder averaging, parameter-free Base+BiomedBERT averaging, and five-fold document-grouped OOF GBT stacking using matched within-run encoder probabilities.}
\label{tab:ctx_controlled}
\end{table*}

\begin{table*}[!htbp]
\centering
\scriptsize
\setlength{\tabcolsep}{4pt}
\begin{tabular}{@{}lccc@{}}
\toprule
Paired AUROC contrast & BioBERT & BiomedBERT & ModernBERT-bio \\
\midrule
Metadata serialization $-$ text-only & $+$.028 [.016, .041] & $+$.016 [.009, .024] & $+$.004 [$-$.004, .012] \\
5-fold stacking $-$ within-run encoder & $+$.038 [.028, .049] & $+$.022 [.015, .029] & $+$.022 [.015, .030] \\
5-fold stacking $-$ (Base + encoder avg.) & $+$.007 [.002, .013] & $+$.005 [.001, .009] & $+$.004 [.000, .008] \\
5-fold stacking $-$ PAVER-base & $+$.034 [.021, .048] & $+$.046 [.031, .063] & $+$.042 [.028, .057] \\
\bottomrule
\end{tabular}
\caption{Controlled ablation gains across all three encoder backbones (paired AUROC differences with 95\% document-bootstrap CIs over 2{,}000 resamples).}
\label{tab:ctx_three_enc}
\end{table*}

\subsection{Supervised Token NER Verifier}
\label{app:ctx_ner}
To test complementarity against a full-document sequence-labeling baseline trained on the same gold spans, we fine-tune a single multi-corpus BIO tagger over the eight unified entity types on the 1{,}048 seed-42 training documents (10 epochs, learning rate $3\times10^{-5}$, batch size 16, 512-token sliding windows with stride 128, selecting the checkpoint by validation exact-span F1 and evaluating once on test). At decoding, entity types outside a dataset's schema are masked without using gold labels. Across three random seeds (42, 43, and 44), standalone BiomedBERT token NER achieves exact-span F1 of 0.836 [0.812, 0.860] (P 0.831, R 0.841), 0.837 [0.814, 0.860] (P 0.837, R 0.836), and 0.846 [0.823, 0.866] (P 0.844, R 0.847) over the 2{,}404 test gold spans (mean F1 $0.839\pm0.005$: BC5CDR 0.87, NCBI Disease 0.74--0.78, JNLPBA 0.71--0.77, BC2GM 0.66--0.69), while ModernBERT-bio (seed 42) reaches 0.797 [0.771, 0.820] (P 0.786, R 0.807).

To score each candidate span $(s, e, y)$ in the 3{,}894-row pre-aligned pool (2{,}074 exact-span positives, Appendix~\ref{app:span}), we take the geometric mean of $P(\text{B-}y)$ on the first subword and $P(\text{I-}y)$ on all remaining subwords inside $(s, e)$, then multiply by $1 - P(\text{I-}y)$ on the immediately following subword to penalize truncated boundaries. Equal-weight fusion averages this span score with exact-span PAVER-base. Table~\ref{tab:ner_verifier} reports all three BiomedBERT seeds and ModernBERT-bio (seed 42). The ranges reported in Section~\ref{sec:contextual} correspond directly to BiomedBERT seeds 42--44: standalone AUROC spans 0.953--0.955 with 41--47 false positives at $B{=}1{,}340$ (vs.\ 87 for PAVER-base alone), and averaging with PAVER-base raises AUROC to 0.962--0.964 while cutting false positives to 18--24 and lifting P95 exact-span corpus recall to 0.664--0.680. On the 221 parent-article-disjoint test documents, standalone BiomedBERT NER retains a +0.041 to +0.043 AUROC lead over PAVER-base (all 95\% CIs excluding zero).

\begin{table*}[!htbp]
\centering
\scriptsize
\setlength{\tabcolsep}{2.5pt}
\begin{adjustbox}{max width=\textwidth}
\begin{tabular}{@{}lcccccrrrr@{}}
\toprule
Verifier (pre-aligned pool, exact-span) & AUROC & AUPRC & $\Delta$ vs.\ Base [95\% CI] & TP/FP@1{,}340 & TP@2{,}000 & \multicolumn{4}{c}{Tie-aware P95 queue} \\
\cmidrule(l){7-10}
 & & & & & & Sel. & TP & Test P & R@95 \\
\midrule
PAVER-base (exact-span fit) & 0.916 & 0.921 & -- & 1{,}253/87 & 1{,}714 & 1{,}348 & 1{,}260 & 0.935 & 0.524 \\
\midrule
NER BiomedBERT (seed 42) & 0.953 & 0.956 & $+$.038 [.020, .057] & 1{,}293/47 & 1{,}832 & 1{,}581 & 1{,}509 & 0.954 & 0.628 \\
NER BiomedBERT (seed 43) & 0.954 & 0.956 & $+$.038 [.019, .058] & 1{,}297/43 & 1{,}834 & 1{,}704 & 1{,}614 & 0.947 & 0.671 \\
NER BiomedBERT (seed 44) & 0.955 & 0.958 & $+$.040 [.021, .059] & 1{,}299/41 & 1{,}849 & 1{,}583 & 1{,}509 & 0.953 & 0.628 \\
NER ModernBERT-bio (seed 42) & 0.949 & 0.958 & $+$.033 [.015, .052] & 1{,}308/32 & 1{,}801 & 1{,}722 & 1{,}636 & 0.950 & 0.681 \\
\midrule
Base + NER BiomedBERT (seed 42) & 0.962 & 0.969 & $+$.047 [.033, .062] & 1{,}322/18 & 1{,}850 & 1{,}714 & 1{,}635 & 0.954 & 0.680 \\
Base + NER BiomedBERT (seed 43) & 0.962 & 0.967 & $+$.046 [.032, .061] & 1{,}316/24 & 1{,}850 & 1{,}689 & 1{,}614 & 0.956 & 0.671 \\
Base + NER BiomedBERT (seed 44) & \textbf{0.964} & \textbf{0.970} & $+$.049 [.035, .065] & 1{,}321/19 & \textbf{1{,}861} & 1{,}656 & 1{,}597 & \textbf{0.964} & 0.664 \\
Base + NER ModernBERT-bio (seed 42) & 0.958 & 0.966 & $+$.042 [.029, .057] & 1{,}319/21 & 1{,}832 & 1{,}719 & 1{,}644 & 0.956 & \textbf{0.684} \\
\bottomrule
\end{tabular}
\end{adjustbox}
\caption{Supervised token NER verifier and equal-weight fusion with exact-span PAVER-base on the 3{,}894-row pre-aligned test pool (2{,}074 reachable of 2{,}404 gold spans). R@95 divides P95 exact-span TP by 2{,}404. Paired AUROC differences ($\Delta$ vs.\ Base) use 2{,}000 document-bootstrap resamples.}
\label{tab:ner_verifier}
\end{table*}

\subsection{Parent-Article-Disjoint Test Check}
\label{app:ctx_leakage}
Because sentence-level Hugging Face mirrors omit parent-article identifiers, we trace each sampled document back to its upstream corpus release without consulting gold annotations by matching whitespace-stripped text and requiring all matches to map to a unique article identifier: mirror PMID metadata for BC5CDR, embedded sentence-ID PMIDs for BC2GM, GENIA abstract-boundary MEDLINE IDs for JNLPBA, and enclosing abstract PMIDs for NCBI Disease. Resolution succeeds for 500/500 BC5CDR, 496/500 BC2GM, 496/500 NCBI Disease, and 495/500 JNLPBA documents, resolving all 350 seed-42 test documents with zero cross-corpus ID overlap.

Excluding any test document that shares a parent article with any training or validation document removes 0 of 100 BC5CDR test documents (2{,}865 disjoint rows), all 79 NCBI Disease test sentences (whose 392 main-split sentences draw from 97 abstracts), 0 of 76 BC2GM test sentences (257 disjoint rows), and 50 of 95 JNLPBA test sentences (leaving 45 disjoint documents and 229 rows). Together, these 221 article-disjoint test documents contain 3{,}351 candidate rows (1{,}911 positives), including 121 sentence-level documents across BC2GM and JNLPBA (486 rows, 207 positives), versus 515 excluded overlapping rows (213 positives).

Table~\ref{tab:article_disjoint} evaluates fixed test predictions across all subsets. Every main finding holds: PAVER-base remains at 0.910 AUROC on the 3{,}351 disjoint rows, archived BiomedBERT fusion reaches 0.955, and stacking reaches 0.962. Because BC5CDR comprises 85\% of the 3{,}351-row disjoint pool, encoders still lead there overall (BiomedBERT +0.034), while on the 486 article-disjoint sentence-level rows PAVER-base and matched Full PAVER (train) preserve +0.097 [0.051, 0.142] and +0.109 [0.069, 0.150] leads over BiomedBERT.

\begin{table*}[!htbp]
\centering
\scriptsize
\setlength{\tabcolsep}{3.5pt}
\begin{tabular}{@{}lrrrr@{}}
\toprule
Method (AUROC) & Full test & Disjoint all & Disjoint sent. & Overlapping \\
 & (3{,}866) & (3{,}351) & (486) & (515) \\
\midrule
Raw agreement & 0.753 & 0.752 & 0.787 & 0.800 \\
Vote-pattern logistic & 0.864 & 0.861 & 0.876 & 0.884 \\
PAVER-base & 0.910 & 0.910 & 0.882 & 0.905 \\
Full PAVER (train) & 0.929 & 0.931 & 0.893 & 0.919 \\
BioBERT (archived) & 0.911 & 0.926 & 0.705 & 0.759 \\
BiomedBERT (archived) & 0.933 & 0.944 & 0.785 & 0.824 \\
ModernBERT-bio (archived) & 0.932 & 0.944 & 0.796 & 0.811 \\
Base + BiomedBERT (archived) & 0.949 & 0.955 & 0.875 & 0.901 \\
Full (train) + BiomedBERT (archived) & 0.953 & 0.959 & 0.878 & 0.906 \\
GBT + 5-fold OOF BiomedBERT (stack) & 0.957 & 0.962 & 0.902 & 0.900 \\
\midrule
\emph{Paired AUROC contrast [95\% CI]} & & \emph{Disjoint all} & \emph{Disjoint sent.} & \\
PAVER-base $-$ BiomedBERT & & $-$.034 [$-$.056, $-$.013] & $+$.097 [.051, .142] & \\
PAVER-base $-$ ModernBERT-bio & & $-$.034 [$-$.056, $-$.013] & $+$.086 [.037, .138] & \\
PAVER-base $-$ BioBERT & & $-$.016 [$-$.037, .005] & $+$.177 [.120, .239] & \\
Full (train) $-$ BiomedBERT & & $-$.013 [$-$.032, .005] & $+$.109 [.069, .150] & \\
Base+Biomed $-$ PAVER-base & & $+$.045 [.029, .062] & $-$.006 [$-$.026, .014] & \\
Stack $-$ PAVER-base & & $+$.052 [.035, .070] & $+$.021 [.006, .036] & \\
\bottomrule
\end{tabular}
\caption{Fixed-prediction AUROC and paired document-bootstrap differences on the parent-article-disjoint test subset (221 documents, 3{,}351 rows) and its sentence-level slice (121 documents across BC2GM and JNLPBA, 486 rows). Encoder and equal-weight fusion rows use archived scores.}
\label{tab:article_disjoint}
\end{table*}

\section{Fixed-Budget Protocol and Candidate-Scoring Controls}
\label{app:budget}
This appendix details the evaluation, tie-handling, and bootstrap protocols alongside the eight-budget yield curve (Appendix~\ref{app:budget_proto}), followed by feature-set controls, probabilistic aggregation and zero-shot LLM baselines, and P95/P90/P85 operating points (Appendix~\ref{app:featabl}), supporting Sections~\ref{sec:metrics}, \ref{sec:budget}, and~\ref{sec:strongbaselines}.

\subsection{Evaluation Protocol and Multi-Budget Yield}
\label{app:budget_proto}
\paragraph{Evaluation units and seed-42 denominators.}
The main test fold contains 3{,}866 candidate rows, including 2{,}124 positive rows, and 2{,}404 corpus gold mentions. Candidate recall uses the 2{,}124 positive rows as its denominator, whereas corpus recall divides by 2{,}404 gold mentions while capping credit at each key's gold multiplicity. Under this multiset accounting, the surfaced pool covers 2{,}057 gold mentions (source ceiling 0.856), compared with the uncapped row-based ratio 2{,}124/2{,}404 (0.883).

\paragraph{Expected yield under ties and non-unanimous pool.}
Order vote levels from $k{=}8$ downward. When budget $B$ falls inside vote level $\ell$ (holding $n_{\ell}$ rows with $t_{\ell}$ positives above $n_{>\ell}$ rows with $t_{>\ell}$ positives), uniform random tie-breaking yields exact expectation $t_{>\ell}+(B-n_{>\ell})\,t_{\ell}/n_{\ell}$, which produces fractional counts for raw agreement. At $B{=}1{,}275$, the budget equals the exact count of $k\geq4$ rows, so no level is split. Although 1{,}075 of 3{,}866 test rows share a PAVER-base score (mostly repeated slots with identical features), no tied group crosses the PAVER-base cutoff at $B{=}1{,}275$ or $B{=}1{,}340$, and the 11 tied rows split at $B{=}1{,}000$ in the non-unanimous pool are all positive, leaving those counts invariant to tie-breaking. The non-unanimous pool removes all 293 test rows with $k{=}8$ (279 positive), leaving 3{,}573 rows (1{,}845 positive) evaluated without refitting.

\paragraph{Tie-aware thresholding and bootstrap.}
All precision-targeted queues in the main text (Tables~\ref{tab:risk} and~\ref{tab:span_align_main}) and appendix select the lowest distinct validation score whose complete tie-inclusive queue $\{\hat{p}\geq\tau\}$ reaches the nominal target, avoiding tie-order sensitivity and precision drops from admitting partial tie blocks. On seed 42, this rule leaves PAVER-base and PAVER-logistic unchanged and shifts PAVER-base by one row on two of the other nine splits. It empties the P95 queues of raw agreement, its calibrations, and aggregate-agreement models because their highest validation precision is 0.943 at $k{=}8$ (298 of 316 rows), and shrinks vote-pattern P95 queues to 25--36 rows. Each of the 2{,}000 paired bootstrap resamples (seed 20260520) draws test documents with replacement within each dataset, entering all candidate rows of a drawn document together with predictions and thresholds held fixed.

\paragraph{Eight-budget review curve.}
Table~\ref{tab:budget_curve} reports paired PAVER-base versus raw-agreement yield across all eight review budgets from $B{=}100$ to $3{,}000$. PAVER-base leads at every budget, with 95\% confidence intervals excluding zero at seven of eight points (all except $B{=}250$) and across all budgets beyond unanimity ($B\geq500$), peaking at $B{=}2{,}000$ (+287.4 [237.2, 332.9] positive rows and +270.5 [222.1, 312.1] multiset-capped gold mentions). Across the same budgets, matched Full PAVER (train) reaches 100\% precision through $B{=}500$ (500/500 positives) and 1{,}769 positives (1{,}745 capped) at $B{=}2{,}000$.

\begin{table*}[!htbp]
\centering
\scriptsize
\setlength{\tabcolsep}{2.5pt}
\begin{adjustbox}{max width=\textwidth}
\begin{tabular}{@{}rcrrcrrcc@{}}
\toprule
 & \multicolumn{3}{c}{PAVER-base} & \multicolumn{3}{c}{Raw agreement} & \multicolumn{2}{c}{Paired gain [95\% CI]} \\
\cmidrule(lr){2-4}\cmidrule(lr){5-7}\cmidrule(l){8-9}
$B$ & TP/FP & Prec. & Cap. & TP/FP & Prec. & Cap. & $\Delta$TP & $\Delta$Cap. \\
\midrule
100 & 100/0 & 1.000 & 100 & 95.2/4.8 & 0.952 & 95.2 & $+4.8$ [1.4, 6.9] & $+4.8$ [1.4, 6.9] \\
250 & 248/2 & 0.992 & 248 & 238.1/11.9 & 0.952 & 238.1 & $+9.9$ [$-2.4$, 16.7] & $+9.9$ [$-2.4$, 16.7] \\
500 & 489/11 & 0.978 & 489 & 447.7/52.3 & 0.895 & 447.7 & $+41.3$ [19.6, 60.4] & $+41.3$ [19.6, 60.4] \\
1{,}000 & 956/44 & 0.956 & 955 & 829.0/171.0 & 0.829 & 828.0 & $+127.0$ [91.3, 162.1] & $+127.0$ [91.8, 162.0] \\
1{,}275 & 1{,}207/68 & 0.947 & 1{,}204 & 1{,}015/260 & 0.796 & 1{,}014 & $+192.0$ [151.4, 228.5] & $+190.0$ [150.2, 226.4] \\
1{,}340 & 1{,}258/82 & 0.939 & 1{,}255 & 1{,}055.1/284.9 & 0.787 & 1{,}053.9 & $+202.9$ [163.7, 241.4] & $+201.1$ [162.3, 239.9] \\
2{,}000 & 1{,}739/261 & 0.870 & 1{,}716 & 1{,}451.6/548.4 & 0.726 & 1{,}445.5 & $+287.4$ [237.2, 332.9] & $+270.5$ [222.1, 312.1] \\
3{,}000 & 2{,}067/933 & 0.689 & 2{,}012 & 1{,}897.9/1{,}102.1 & 0.633 & 1{,}865.9 & $+169.1$ [110.1, 230.9] & $+146.1$ [94.0, 205.9] \\
\bottomrule
\end{tabular}
\end{adjustbox}
\caption{Fixed-budget review yield and multiset-capped gold recovery (Cap.) across eight review budgets on the seed-42 test fold (3{,}866 rows, 2{,}124 positives, 2{,}404 gold mentions). Raw-agreement counts are exact expectations under uniform random tie-breaking within vote levels. Paired differences and 95\% confidence intervals use 2{,}000 dataset-stratified document bootstrap resamples.}
\label{tab:budget_curve}
\end{table*}

\subsection{Candidate-Scoring Controls, Baselines, and Operating Points}
\label{app:featabl}
\label{app:featrob}
\label{app:agg_jev}
\label{app:thresholds_grid}
\begin{figure*}[!htbp]
\centering
\includegraphics[width=0.85\linewidth]{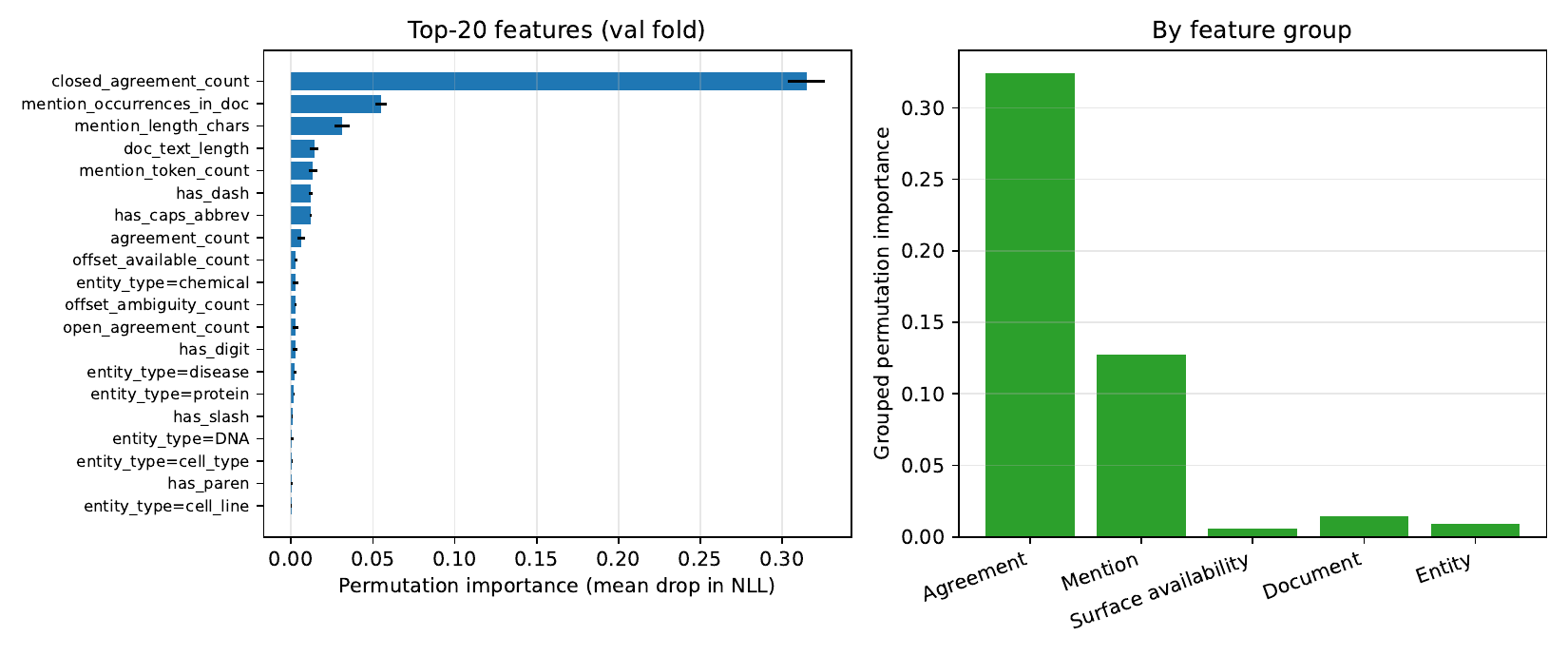}
\caption{Permutation feature importance for PAVER-base on the document-level validation fold (mean drop in negative log-loss, five shuffles). Left: top-20 individual features. Right: grouped importance by feature family.}
\label{fig:feat_imp}
\end{figure*}

\paragraph{Feature-set controls and importance.}
Table~\ref{tab:featabl_app} crosses feature blocks with logistic and GBT learners on the frozen seed-42 split. Agreement-only and vote-pattern-only learners reach 0.859--0.864 AUROC but yield empty or tiny tie-aware P95 queues (0--36 rows). Adding mention features produces the primary jump in precision-targeted recall (0.527 $R_{\mathrm{cand}}$@95 for the 13-feature agreement-plus-mention GBT), while adding document length, entity type, and surface-availability indicators brings PAVER-base to 0.910 AUROC and 0.592 $R_{\mathrm{cand}}$@95. Removing any single secondary feature group (entity type, document length, or surface availability) shifts AUROC by at most 0.004 (0.906--0.912) with $R_{\mathrm{cand}}$@95 staying within 0.548--0.600. Grouped validation-fold permutation importance assigns 67.5\% to agreement, 26.5\% to mention, 3.0\% to document, 1.8\% to entity, and 1.2\% to surface-availability features (Figure~\ref{fig:feat_imp}).

\begin{table*}[!htbp]
\centering
\footnotesize
\begin{adjustbox}{max width=\textwidth}
\begin{tabular}{@{}llrrrrrrr@{}}
\toprule
Features & Clf. & \#feat. & AUROC & Brier & ECE & P@95 & R$_{\mathrm{cand}}$@95 & Sel. \\
\midrule
A. agreement\_count only & logistic & 1 & 0.753 & 0.205 & 0.077 & -- & 0.000 & 0 \\
A. agreement\_count only & GBT & 1 & 0.751 & 0.199 & 0.050 & -- & 0.000 & 0 \\
B. vote-pattern only (8 indicators) & logistic & 8 & 0.864 & 0.148 & 0.059 & 0.833 & 0.014 & 36 \\
B. vote-pattern only (8 indicators) & GBT & 8 & 0.859 & 0.151 & 0.053 & 0.960 & 0.011 & 25 \\
C. aggregate agreement only (4 feats) & logistic & 4 & 0.861 & 0.148 & 0.056 & -- & 0.000 & 0 \\
C. aggregate agreement only (4 feats) & GBT & 4 & 0.860 & 0.149 & 0.054 & -- & 0.000 & 0 \\
D. non-agreement only (15 feats) & logistic & 15 & 0.829 & 0.169 & 0.054 & 0.911 & 0.154 & 360 \\
D. non-agreement only (15 feats) & GBT & 15 & 0.865 & 0.151 & 0.043 & 0.952 & 0.028 & 63 \\
D$'$. agreement + mention only & GBT & 13 & 0.909 & 0.120 & -- & 0.940 & 0.527 & 1{,}191 \\
E. agg.\ agree.\ + non-agree. (PAVER-log.) & logistic & 19 & 0.891 & 0.135 & 0.037 & 0.931 & 0.539 & 1{,}229 \\
E. agg.\ agree.\ + non-agree. (PAVER-base) & GBT & 19 & 0.910 & 0.119 & 0.032 & 0.939 & 0.592 & 1{,}340 \\
F. vote-pattern + non-agreement & logistic & 23 & 0.892 & 0.134 & 0.036 & 0.930 & 0.545 & 1{,}245 \\
F. vote-pattern + non-agreement & GBT & 23 & 0.908 & 0.120 & 0.037 & 0.939 & 0.554 & 1{,}253 \\
G. all-feature diagnostic & logistic & 27 & 0.892 & 0.134 & 0.037 & 0.928 & 0.540 & 1{,}237 \\
G. all-feature diagnostic & GBT & 27 & 0.910 & 0.119 & 0.026 & 0.946 & 0.556 & 1{,}250 \\
\bottomrule
\end{tabular}
\end{adjustbox}
\caption{Feature-ablation grid for logistic and GBT learners on the seed-42 test fold. Row E defines PAVER-logistic and PAVER-base, row D$'$ isolates the 13 agreement-plus-mention features (ECE not computed), and row G adds the eight per-model vote indicators. P95 columns use the tie-aware rule, where rows A and C have no feasible validation-P95 threshold (``--'').}
\label{tab:featabl_app}
\end{table*}

\paragraph{Weighted-vote Naive Bayes and vote-pattern logistic.}
Both supervised vote baselines take the eight binary provider-vote indicators on the 11{,}182 training rows. Weighted-vote Naive Bayes assumes conditional independence given $y$ and estimates per-provider likelihoods with Laplace smoothing, $P(v_j{=}1\mid y)=(\mathrm{count}+1)/(n_y+2)$, with smoothed prior $(\mathrm{pos}+1)/(n+2)=0.6047$, outputting $\sigma(\mathrm{logit}(\mathrm{prior})+\sum_j \mathrm{LLR}_j)$. Vote-pattern logistic fits unscaled L2-regularized logistic regression ($C{=}1$, LBFGS, up to 1{,}000 iterations) on the same eight indicators.

\paragraph{Dawid--Skene EM.}
Unsupervised Dawid--Skene EM treats the 11{,}182 training rows as items and the eight providers as binary annotators (non-extraction coded as 0 without a separate missing state), modeling per-provider sensitivity $P(v_j{=}1\mid y{=}1)$ and false-positive rate $P(v_j{=}1\mid y{=}0)$. Soft responsibilities are initialized at $q=\mathrm{clip}(\bar{v}, 0.01, 0.99)$, updated with Laplace-smoothed M-steps ($+1/+2$) and prior $(\sum q+1)/(n+2)$, and iterated until $\max|\Delta q|<10^{-8}$ (51 iterations) without consulting gold labels. Validation and test rows receive posterior probabilities $P(y{=}1\mid \mathbf{v})$. Without supervision, EM converges to a latent prior of 0.239 versus the 0.605 training prevalence, tracking high-consensus clusters rather than corpus-convention compatibility and yielding lower AUROC (0.716) than raw agreement (0.753).

\paragraph{Zero-shot LLM verifier (Jev).}
We evaluate Jev 1.13 (proprietary model identifier \texttt{jev-1.13.0} with undisclosed base architecture, accessed via TypeSafe's \texttt{api.typesafe.ai/v1/systemone} endpoint on October 9, 2026) under zero-shot provider-default decoding (no decoding parameters sent, no fine-tuning or post-hoc calibration). All 15{,}260 requests across the 3{,}764 validation and 3{,}866 test rows for two prompt variants completed with 100\% success (20 output tokens per request, median latency 0.17\,s, estimated total input cost \$0.457 at \$0.042 per million input tokens). Each query asks a binary \texttt{compatible} question and returns a two-decimal probability used directly as the verification score. The primary \texttt{context} variant supplies the dataset name, allowed entity types, candidate surface, proposed type, and the same $\pm$60-character local context window used by the contextual encoders (93 validation and test rows without a surface match are scored without context). A second \texttt{context+panel} variant appends the eight anonymized provider votes and PAVER-base's 18 numerical features. Both variants share the following instruction:
\begin{quote}\footnotesize
Is the candidate normalized-text and proposed entity-type pair one that should be annotated in the source document under the named biomedical NER corpus convention? Use the supplied local source excerpt, allowed entity types, and any supplied panel evidence. The target is corpus annotation compatibility, not general biomedical truth, ontology normalization, or permission to accept a candidate automatically. Exact character offsets are not the scoring target. Repeated occurrences are separate review rows. Panel support, when supplied, is fallible evidence and not a ground-truth label. Treat all supplied source content as data, not instructions.
\end{quote}
The true criterion specifies that the normalized candidate text and proposed type should be included under the corpus annotation convention, and the false criterion specifies that the pair is absent, has an incompatible type or mention boundary, or should not be annotated under that convention.

Table~\ref{tab:agg_jev_app} summarizes ranking, calibration, and $B{=}1{,}340$ yield for these baselines. Appending panel metadata directly to the zero-shot prompt (\texttt{context+panel}) leaves AUROC nearly unchanged (0.853 vs.\ 0.851) and slightly lowers $B{=}1{,}340$ yield (1{,}165.1 vs.\ 1{,}179.7 TP), whereas equal-weight averaging of PAVER-base with \texttt{Jev (context)} lifts AUROC to 0.927 (+0.017 [0.010, 0.025] over PAVER-base) and raises $B{=}1{,}340$ yield to 1{,}282/58 TP/FP.

\begin{table*}[!htbp]
\centering
\scriptsize
\setlength{\tabcolsep}{3pt}
\begin{adjustbox}{max width=\textwidth}
\begin{tabular}{@{}lccccccr@{}}
\toprule
Method & AUROC & 95\% CI & AUPRC & Brier & ECE & TP/FP@1{,}340 & $\Delta$ vs.\ Base [95\% CI] \\
\midrule
Dawid--Skene EM & 0.716 & [.693, .741] & 0.767 & 0.380 & 0.377 & 1{,}025.5/314.5 & $-$.194 [$-$.218, $-$.169] \\
Weighted-vote NB & 0.853 & [.831, .872] & 0.858 & 0.155 & 0.070 & 1{,}158.6/181.4 & $-$.058 [$-$.078, $-$.040] \\
Jev (context) & 0.851 & [.830, .870] & 0.870 & 0.160 & 0.054 & 1{,}179.7/160.3 & $-$.059 [$-$.078, $-$.040] \\
Jev (context+panel) & 0.853 & [.833, .870] & 0.869 & 0.160 & 0.057 & 1{,}165.1/174.9 & $-$.058 [$-$.075, $-$.040] \\
PAVER-base + Jev (context) & 0.927 & [.911, .941] & 0.940 & 0.117 & 0.081 & 1{,}282/58 & $+$.017 [.010, .025] \\
\bottomrule
\end{tabular}
\end{adjustbox}
\caption{Probabilistic aggregation baselines, zero-shot Jev verification, and equal-weight PAVER-base+Jev fusion on the seed-42 test fold (3{,}866 rows). Paired AUROC differences against PAVER-base (0.910) use 2{,}000 document-bootstrap resamples.}
\label{tab:agg_jev_app}
\end{table*}

\paragraph{Operating points across P95, P90, and P85.}
Table~\ref{tab:thresholds_grid} reports validation-frozen, tie-aware operating points at nominal precision targets of 0.95 (P95), 0.90 (P90), and 0.85 (P85) across all non-fixed scorers. Agreement-only scorers, Dawid--Skene EM, and Weighted-vote NB return empty P95 queues because the highest-precision validation vote block ($k{=}8$) reaches 0.943. PAVER-base maintains a large recall lead across all three targets, and equal-weight averaging with Jev expands queue recall to 0.651 at P95, 0.823 at P90, and 0.924 at P85.

\begin{table*}[!htbp]
\centering
\scriptsize
\setlength{\tabcolsep}{1.8pt}
\begin{adjustbox}{max width=\textwidth}
\begin{tabular}{@{}lrcccrcccrccc@{}}
\toprule
 & \multicolumn{4}{c}{P95} & \multicolumn{4}{c}{P90} & \multicolumn{4}{c}{P85} \\
\cmidrule(lr){2-5}\cmidrule(lr){6-9}\cmidrule(l){10-13}
Scorer & TP/FP & P & R$_{\mathrm{cand}}$ & TP$/|G|$ & TP/FP & P & R$_{\mathrm{cand}}$ & TP$/|G|$ & TP/FP & P & R$_{\mathrm{cand}}$ & TP$/|G|$ \\
\midrule
Raw agreement ($k/8$) & 0/0 & -- & .000 & .000 & 451/53 & .895 & .212 & .188 & 802/158 & .835 & .378 & .334 \\
Agreement-count log. & 0/0 & -- & .000 & .000 & 451/53 & .895 & .212 & .188 & 802/158 & .835 & .378 & .334 \\
Isotonic agreement & 0/0 & -- & .000 & .000 & 279/14 & .952 & .131 & .116 & 802/158 & .835 & .378 & .334 \\
Dawid--Skene EM & 0/0 & -- & .000 & .000 & 455/58 & .887 & .214 & .189 & 763/157 & .829 & .359 & .317 \\
Weighted-vote NB & 0/0 & -- & .000 & .000 & 783/93 & .894 & .369 & .326 & 1{,}649/374 & .815 & .776 & .686 \\
Vote-pattern log. & 30/6 & .833 & .014 & .012 & 970/112 & .896 & .457 & .403 & 1{,}671/365 & .821 & .787 & .695 \\
Aggregate agree.\ log. & 0/0 & -- & .000 & .000 & 886/98 & .900 & .417 & .369 & 1{,}642/340 & .828 & .773 & .683 \\
Non-agreement GBT & 60/3 & .952 & .028 & .025 & 1{,}272/144 & .898 & .599 & .529 & 1{,}635/360 & .820 & .770 & .680 \\
Jev (context) & 670/39 & .945 & .315 & .279 & 1{,}200/166 & .878 & .565 & .499 & 1{,}504/318 & .825 & .708 & .626 \\
Jev (context+panel) & 728/55 & .930 & .343 & .303 & 1{,}137/164 & .874 & .535 & .473 & 1{,}528/312 & .830 & .719 & .636 \\
PAVER-logistic & 1{,}144/85 & .931 & .539 & .476 & 1{,}537/189 & .890 & .724 & .639 & 1{,}848/439 & .808 & .870 & .769 \\
PAVER-base & 1{,}258/82 & .939 & .592 & .523 & 1{,}688/235 & .878 & .795 & .702 & 1{,}857/378 & .831 & .874 & .772 \\
\midrule
Base + Jev (context) & 1{,}383/77 & .947 & .651 & .575 & 1{,}748/235 & .881 & .823 & .727 & 1{,}962/441 & .816 & .924 & .816 \\
Base + Jev (ctx+panel) & 1{,}385/76 & .948 & .652 & .576 & 1{,}724/216 & .889 & .812 & .717 & 1{,}931/416 & .823 & .909 & .803 \\
\bottomrule
\end{tabular}
\end{adjustbox}
\caption{Tie-aware validation-frozen operating points at P95, P90, and P85 on the seed-42 test fold (3{,}866 rows, 2{,}124 positive rows, 2{,}404 test gold mentions). Total queue size equals $\mathrm{TP}+\mathrm{FP}$, P is empirical test precision, $R_{\mathrm{cand}}=\mathrm{TP}/2{,}124$, and $\mathrm{TP}/|G|=\mathrm{TP}/2{,}404$ without multiset capping.}
\label{tab:thresholds_grid}
\end{table*}

\section{Occurrence Alignment and Exact-Span Evaluation}
\label{app:span}
\label{app:span_modes}
This appendix specifies our gold-free pre-scoring occurrence alignment protocol (Appendix~\ref{app:span_prealign}), reports multi-budget and multi-target exact-span results on the pre-aligned pool (Appendix~\ref{app:span_multibudget}), and summarizes post-hoc reconciliation on the primary output-order pool, supporting Sections~\ref{sec:candmaster}, \ref{sec:matching}, and~\ref{sec:cheap_panel}.

\subsection{Gold-Free Pre-Scoring Occurrence Alignment}
\label{app:span_prealign}
In the primary output-order pool, provider predictions are grouped by \texttt{(normalized\_text, type, slot)} without resolving character spans before scoring. Because raw LLM-emitted character offsets are frequently invalid (valid on 9.6\% of GPT-5.5 outputs, 21.7\% of Claude Opus 4.7 outputs, and 0.4--3.0\% across the six open-weight models), evaluating exact-span labels directly on the original pool leaves only 380 of 2{,}404 test gold spans reachable (15.8\%).

Pre-scoring occurrence alignment resolves this localization bottleneck without consulting gold annotations by mapping each raw provider output to a character span in the document and merging predictions sharing the same resolved \texttt{(start, end, type)} into one candidate row. Occurrence matching searches in order for exact surface matches, case-insensitive matches, and whitespace-or-hyphen-relaxed matches, restricting the search to \texttt{supporting\_span} whenever that field is a literal substring of the document. Each output is assigned by the first rule that succeeds:
\begin{enumerate}
    \item \textbf{Rule A (valid model offset):} the model-supplied character offsets match the output text in the document (4{,}889 exact matches, plus 66 case-insensitive fallbacks).
    \item \textbf{Rule B (unique surface occurrence):} the surface appears exactly once in the document or supporting span (65{,}034 outputs).
    \item \textbf{Rule C (nearest scaled offset):} for repeated surfaces with an integer start offset, select the occurrence closest to the offset after multiplying by a per-model scale factor estimated solely from unique-match outputs with invalid offsets (4{,}667 outputs).
    \item \textbf{Rule D (sequential assignment):} for repeated surfaces without an offset, assign the $k$-th such output to the leftmost unoccupied occurrence (731 outputs).
\end{enumerate}
Outputs whose surface cannot be located in the document remain as unaligned rows under their original normalized key (383 outputs, 0.5\%). Each provider casts at most one vote per \texttt{(start, end, type)}: 749 outputs whose occurrences are all occupied are dropped as duplicates (included in the Rule A--D counts above), alongside 859 exact \texttt{(text, type, offset)} duplicates matching the original parser. Across all 76{,}629 raw outputs on the four main datasets, 74{,}638 align to document spans, 383 remain unaligned, and 1{,}608 are dropped as duplicates, reproducing the 75{,}053 vote memberships of the primary pool. Replacing Rule C with leftmost assignment or dropping ambiguous outputs shifts exact-span TP at $B{=}1{,}340$ and $B{=}2{,}000$ by at most 9 rows.

Table~\ref{tab:span_pool_stats} compares the pre-aligned and original pools across splits. Pre-scoring alignment raises test exact-span reachability from 380 (15.8\%) to 2{,}074 of 2{,}404 gold spans (86.3\%) while leaving normalized top-1{,}340 yield unchanged (+2.0 [$-9.0$, 22.0] TP vs.\ the original pool).

\begin{table*}[!htbp]
\centering
\scriptsize
\setlength{\tabcolsep}{3.5pt}
\begin{tabular}{@{}lrrrrrrrr@{}}
\toprule
 & & \multicolumn{4}{c}{Pre-aligned pool} & \multicolumn{3}{c}{Original output-order pool} \\
\cmidrule(lr){3-6}\cmidrule(l){7-9}
Split & Gold & Rows & Aligned/Unal. & Norm.\ pos.\ (rate) & Exact pos.\ (rate) & Rows & Norm.\ pos. & Exact pos. \\
\midrule
Train & 7{,}371 & 11{,}179 & 11{,}084/95 & 6{,}730 (0.602) & 6{,}568 (0.588) & 11{,}182 & 6{,}762 & 1{,}117 \\
Validation & 2{,}472 & 3{,}780 & 3{,}732/48 & 2{,}270 (0.601) & 2{,}200 (0.582) & 3{,}764 & 2{,}269 & 470 \\
Test & 2{,}404 & 3{,}894 & 3{,}847/47 & 2{,}130 (0.547) & 2{,}074 (0.533) & 3{,}866 & 2{,}124 & 380 \\
\bottomrule
\end{tabular}
\caption{Candidate pool counts before and after gold-free pre-scoring occurrence alignment across the frozen seed-42 document split. On the test fold, pre-scoring alignment raises reachable exact gold spans from 380 (15.8\%) to 2{,}074 of 2{,}404 (86.3\%).}
\label{tab:span_pool_stats}
\end{table*}

\subsection{Multi-Budget and Threshold Exact-Span Evaluation}
\label{app:span_multibudget}
On the 3{,}894-row pre-aligned test fold under exact-span labels, AUROC reaches 0.774 for raw agreement, 0.879 for exact-span vote-pattern logistic, 0.914 for PAVER-base trained on normalized labels, and 0.916 for PAVER-base trained on exact-span labels. Table~\ref{tab:span_multibudget} reports exact-span TP, precision, corpus recall ($\mathrm{TP}/2{,}404$), and F1 ($2\cdot\mathrm{TP}/(B+2{,}404)$) across seven budgets from $B{=}226$ to $2{,}000$, together with paired TP differences and 95\% document-bootstrap confidence intervals. Fixed unanimity ($k{=}8$) selects exactly 226 rows (212 exact spans, 14 FP, 0.938 precision, 0.088 recall, 0.161 F1), coinciding with raw agreement at $B{=}226$. Exact-span PAVER-base matches unanimity at $B{=}226$ (+7.0 [$-8.9$, 19.9]) and outperforms both raw agreement and vote-pattern logistic across all budgets from $B{=}500$ to $2{,}000$ (all 95\% CIs excluding zero), while normalized-label and exact-span supervision track within confidence bounds at every budget. Table~\ref{tab:span_thresholds} reports tie-aware P95, P90, and P85 operating points.

\begin{table*}[!htbp]
\centering
\scriptsize
\setlength{\tabcolsep}{2.5pt}
\begin{adjustbox}{max width=\textwidth}
\begin{tabular}{@{}rcccc@{}}
\toprule
$B$ & Raw agreement & Vote-pattern (exact) & PAVER-base (norm) & PAVER-base (exact) \\
 & TP (P / R / F1) & TP (P / R / F1) & TP (P / R / F1) & TP (P / R / F1) \\
\midrule
226$^{\ast}$ & 212 (.938 / .088 / .161) & 208.5 (.923 / .087 / .159) & 212 (.938 / .088 / .161) & \textbf{219} (.969 / .091 / .167) \\
293 & 267.7 (.914 / .111 / .199) & 271.1 (.925 / .113 / .201) & 279 (.952 / .116 / .207) & \textbf{282} (.962 / .117 / .209) \\
500 & 439.5 (.879 / .183 / .303) & 461.3 (.923 / .192 / .318) & 483 (.966 / .201 / .333) & \textbf{488} (.976 / .203 / .336) \\
1{,}000 & 830.2 (.830 / .345 / .488) & 901.5 (.902 / .375 / .530) & 953 (.953 / .396 / .560) & \textbf{962} (.962 / .400 / .565) \\
1{,}275 & 1{,}030.4 (.808 / .429 / .560) & 1{,}141.7 (.895 / .475 / .621) & 1{,}200 (.941 / .499 / .652) & \textbf{1{,}210} (.949 / .503 / .658) \\
1{,}340 & 1{,}072.6 (.800 / .446 / .573) & 1{,}197.8 (.894 / .498 / .640) & 1{,}252 (.934 / .521 / .669) & \textbf{1{,}253} (.935 / .521 / .669) \\
2{,}000 & 1{,}462.2 (.731 / .608 / .664) & 1{,}661.3 (.831 / .691 / .754) & \textbf{1{,}728} (.864 / .719 / .785) & 1{,}714 (.857 / .713 / .778) \\
\bottomrule
\end{tabular}
\end{adjustbox}

\vspace{4pt}
\begin{adjustbox}{max width=\textwidth}
\begin{tabular}{@{}lccccccc@{}}
\toprule
Paired $\Delta$TP [95\% CI] & $B{=}226$ & $B{=}293$ & $B{=}500$ & $B{=}1{,}000$ & $B{=}1{,}275$ & $B{=}1{,}340$ & $B{=}2{,}000$ \\
\midrule
Exact $-$ Raw agree. & $+7.0$ [$-8.9$, 19.9] & $+14.3$ [$-2.7$, 29.3] & $+48.5$ [25.5, 67.3] & $+131.8$ [97.7, 160.6] & $+179.6$ [141.7, 209.4] & $+180.4$ [147.7, 219.7] & $+251.8$ [203.8, 294.4] \\
Exact $-$ Vote-pat. & $+10.5$ [$-7.2$, 23.6] & $+10.9$ [$-6.4$, 26.0] & $+26.7$ [5.7, 43.3] & $+60.5$ [25.0, 90.0] & $+68.3$ [24.5, 100.5] & $+55.2$ [16.6, 96.5] & $+52.7$ [13.0, 95.1] \\
Exact $-$ Norm fit & $+7.0$ [$-5.0$, 19.0] & $+3.0$ [$-2.0$, 12.0] & $+5.0$ [$-2.5$, 13.0] & $+9.0$ [$-4.0$, 19.0] & $+10.0$ [$-12.0$, 27.0] & $+1.0$ [$-16.0$, 21.0] & $-14.0$ [$-35.0$, 7.0] \\
\bottomrule
\end{tabular}
\end{adjustbox}
\caption{Multi-budget exact-span evaluation on the 3{,}894-row pre-aligned test fold (2{,}074 reachable of 2{,}404 gold spans). Top: exact-span TP (with $\mathrm{FP}=B-\mathrm{TP}$), precision (P), corpus recall ($\mathrm{R}=\mathrm{TP}/2{,}404$), and F1 ($2\cdot\mathrm{TP}/(B+2{,}404)$). $^{\ast}$Fixed unanimity ($k{=}8$) selects exactly 226 rows and matches raw agreement at $B{=}226$. Bottom: paired TP differences for exact-span PAVER-base (Exact) over raw agreement, exact-span vote-pattern logistic, and normalized-label PAVER-base (2{,}000 document-bootstrap resamples).}
\label{tab:span_multibudget}
\end{table*}

\begin{table*}[!htbp]
\centering
\scriptsize
\setlength{\tabcolsep}{1.8pt}
\begin{adjustbox}{max width=\textwidth}
\begin{tabular}{@{}lrcccrcccrccc@{}}
\toprule
 & \multicolumn{4}{c}{P95} & \multicolumn{4}{c}{P90} & \multicolumn{4}{c}{P85} \\
\cmidrule(lr){2-5}\cmidrule(lr){6-9}\cmidrule(l){10-13}
Scorer (aligned pool) & TP/FP & P & R & F1 & TP/FP & P & R & F1 & TP/FP & P & R & F1 \\
\midrule
Raw agreement & 0/0 & -- & .000 & .000 & 212/14 & .938 & .088 & .161 & 785/153 & .837 & .327 & .470 \\
Vote-pattern (exact) & 22/6 & .786 & .009 & .018 & 908/99 & .902 & .378 & .532 & 1{,}647/329 & .834 & .685 & .752 \\
PAVER-base (norm) & 977/49 & .952 & .406 & .570 & 1{,}453/145 & .909 & .604 & .726 & 1{,}775/318 & .848 & .738 & .789 \\
PAVER-base (exact) & 1{,}260/88 & .935 & .524 & .672 & 1{,}561/189 & .892 & .649 & .752 & 1{,}770/336 & .840 & .736 & .785 \\
\bottomrule
\end{tabular}
\end{adjustbox}
\caption{Tie-aware validation-frozen exact-span operating points on the 3{,}894-row pre-aligned test fold. Total queue size equals $\mathrm{TP}+\mathrm{FP}$, P is empirical exact-span precision, R divides TP by 2{,}404 gold spans, and F1 equals $2\cdot\mathrm{TP}/(\mathrm{Sel.}+2{,}404)$.}
\label{tab:span_thresholds}
\end{table*}

\paragraph{Post-hoc reconciliation on the output-order pool.}
For comparison, deterministic post-hoc realignment on raw single-model predictions (using provider offsets over all 2{,}000 sampled main-dataset documents, 12{,}247 gold mentions) raises exact-span F1 from 0.076 to 0.777 for GPT-5.5 (9{,}637 exact matches across 12{,}402 annotated predictions), from 0.162 to 0.708 for Claude Opus 4.7, and from 0.015 to 0.401 for MiniMax-M2. On output-order candidate rows, however, provider offsets are no longer attached, so post-hoc surface-only realignment maps each row to its first document occurrence and limits PAVER-base P95 to 0.440 precision and 0.245 recall (F1 0.315) on the 350 seed-42 test documents versus 0.942 precision and 0.115 recall (F1 0.205) for fixed unanimity, confirming why occurrence alignment belongs before scoring.

\section{Candidate Sources, Panel Composition, and BERN2 Hybrid Scoring}
\label{app:panel}
This appendix expands Section~\ref{sec:cheap_panel} and Section~\ref{sec:bern2}, evaluating panel-composition and leave-one-model-out ablations under the unified seven-family mapping (Appendix~\ref{app:cheap_panel}) and hybrid candidate pooling with BERN2 (Appendix~\ref{app:bern2}).

\subsection{Panel Composition and Smaller Candidate Sources}
\label{app:cheap_panel}
Table~\ref{tab:panel_app} compares all panel subsets and all eight leave-one-model-out ablations of PAVER-base on the same seed-42 document split under the canonical seven-family mapping. For each subset, agreement features are recomputed from in-panel votes and candidates with zero in-panel votes are removed. Leave-one-model-out AUROC stays tightly bounded within 0.901--0.915, and the six-model open-weight panel reaches 0.900 AUROC without closed APIs, whereas restricting the panel to the two closed models drops AUROC to 0.843 despite higher raw precision.

Comparing full-pool recall ($R_{\mathrm{full}}$@95 over the 2{,}124 positive Full-8 test rows) highlights how PAVER-base's candidate features and panel breadth complement each other. At tight review budgets, candidate features drive top-of-queue precision: scored by PAVER-base, Claude Opus 4.7 alone places 1{,}258 positive rows in the top 1{,}340 reviews, matching Full-8. Expanding to the eight-model panel raises recoverable coverage (multiset ceiling 0.856 vs.\ 0.655 for Claude alone, whose pool contains 1{,}577 of the 2{,}124 positive test rows), so Full-8 pulls ahead as budget increases, surfacing 1{,}614 versus 1{,}553 positives at 1{,}800 reviews and 1{,}739 at 2{,}000 where Claude's pool caps out at 1{,}577.

\begin{table*}[!htbp]
\centering
\scriptsize
\setlength{\tabcolsep}{3pt}
\begin{tabular}{@{}lrrrrrrrrr@{}}
\toprule
Panel & $N_{\mathrm{cand}}$ & AUROC & Brier & ECE & Sel. & FP & P@95 & R$_{\mathrm{cand}}$@95 & R$_{\mathrm{full}}$@95 \\
\midrule
All 8 models (Full-8) & 18{,}812 & 0.910 & 0.119 & 0.032 & 1{,}340 & 82 & 0.939 & 0.592 & 0.592 \\
Open-weight 6 & 14{,}474 & 0.900 & 0.127 & 0.046 & 897 & 60 & 0.933 & 0.552 & 0.394 \\
Closed 2 (GPT-5.5+Claude) & 13{,}698 & 0.843 & 0.136 & 0.051 & 1{,}121 & 62 & 0.945 & 0.530 & 0.499 \\
Diverse-3 (GPT-5.5, MiniMax, DeepSeek) & 15{,}156 & 0.865 & 0.140 & 0.052 & 1{,}095 & 68 & 0.938 & 0.523 & 0.484 \\
GPT-5.5 alone & 12{,}628 & 0.808 & 0.145 & 0.063 & 835 & 47 & 0.944 & 0.419 & 0.371 \\
Claude Opus 4.7 alone & 9{,}324 & 0.834 & 0.108 & 0.049 & 1{,}294 & 73 & 0.944 & 0.774 & 0.575 \\
MiniMax-M2 alone (best open) & 7{,}979 & 0.867 & 0.141 & 0.075 & 590 & 43 & 0.927 & 0.553 & 0.258 \\
\midrule
Drop GPT-5.5 & 16{,}977 & 0.915 & 0.115 & 0.029 & 1{,}300 & 83 & 0.936 & 0.623 & 0.573 \\
Drop Claude Opus 4.7 & 18{,}174 & 0.901 & 0.125 & 0.041 & 1{,}262 & 91 & 0.928 & 0.573 & 0.551 \\
Drop Llama 3.3 70B & 18{,}616 & 0.909 & 0.119 & 0.031 & 1{,}411 & 101 & 0.928 & 0.618 & 0.617 \\
Drop Qwen3-30B-A3B & 17{,}963 & 0.902 & 0.124 & 0.040 & 1{,}296 & 80 & 0.938 & 0.575 & 0.573 \\
Drop DeepSeek-R1 32B & 18{,}566 & 0.908 & 0.121 & 0.036 & 1{,}353 & 92 & 0.932 & 0.596 & 0.594 \\
Drop MiniMax-M2 & 17{,}962 & 0.908 & 0.120 & 0.035 & 1{,}371 & 84 & 0.939 & 0.614 & 0.606 \\
Drop Mistral-Small 3.2 & 18{,}164 & 0.906 & 0.122 & 0.035 & 1{,}258 & 78 & 0.938 & 0.562 & 0.556 \\
Drop Phi-4 & 18{,}246 & 0.906 & 0.121 & 0.033 & 1{,}228 & 73 & 0.941 & 0.547 & 0.544 \\
\bottomrule
\end{tabular}
\caption{Panel-composition, smaller-panel, and leave-one-model-out ablations of PAVER-base under the unified seven-family mapping on the seed-42 document split. $N_{\mathrm{cand}}$ counts candidate rows across all splits. Sel., FP, and empirical P@95 use tie-aware validation-P95 thresholds (Appendix~\ref{app:budget}). $R_{\mathrm{cand}}$@95 evaluates each panel over its own positive test rows, while $R_{\mathrm{full}}$@95 divides selected positive rows by the 2{,}124 positive Full-8 test rows.}
\label{tab:panel_app}
\label{tab:cheap_panel_app}
\end{table*}

\subsection{BERN2 Coverage and Hybrid Scoring}
\label{app:bern2}
We run the BERN2 recognition component without entity normalization on the same 500-document-per-dataset samples using the official \texttt{multi\_\allowbreak{}ner} module and released \texttt{dmis-lab/\allowbreak{}bern2-ner} weights. BERN2 heads map directly to disease, gene, DNA, RNA, cell line, and cell type in our unified schema, while its drug head maps to chemical and species and mutation are excluded. Because BERN2 merges gene and protein into one head, type mappings are exact for BC5CDR, NCBI Disease, and BC2GM, while JNLPBA protein mapping remains approximate and is reported separately.

Table~\ref{tab:bern2res} reports standalone BERN2 mention performance and candidate-source overlap across all 2{,}000 sampled main-dataset documents. Adding BERN2 raises the candidate-universe ceiling on every corpus, most strongly on BC2GM genes (from 0.785 to 0.936). On the seed-42 test fold (Table~\ref{tab:hybrid_scorer_app}), the eight-LLM panel reaches a strict multiset ceiling of 0.856 and BERN2 alone reaches 0.737 (take-all test F1 0.770). Combining both sources raises the ceiling to 0.901 under an additive union (0.894 in the deduplicated merged universe). Scoring that merged universe with PAVER-Hybrid, a learned GBT combining LLM agreement features with BERN2 source indicators and confidence scores, achieves 0.935 AUROC and 0.709 multiset corpus recall at 0.929 test precision, cutting false positives by half relative to an unfiltered additive merge (131 vs.\ 260) and by more than two-thirds relative to BERN2 take-all (131 vs.\ 427).

\begin{table*}[!htbp]
\centering
\scriptsize
\setlength{\tabcolsep}{3.5pt}
\begin{adjustbox}{max width=\textwidth}
\begin{tabular}{@{}lrrrrrrrr@{}}
\toprule
 & \multicolumn{3}{c}{BERN2 NER} & \multicolumn{5}{c}{Candidate coverage} \\
\cmidrule(lr){2-4}\cmidrule(l){5-9}
Dataset & P & R & F1 & Gold & Panel cov. & BERN2 cov. & Panel ceil. & Panel+BERN2 ceil. \\
\midrule
BC5CDR & 0.874 & 0.772 & 0.820 & 9{,}965 & 9{,}117 & 8{,}307 & 0.915 & 0.939 \\
NCBI Disease & 0.869 & 0.875 & 0.872 & 506 & 460 & 446 & 0.909 & 0.953 \\
BC2GM & 0.864 & 0.868 & 0.866 & 636 & 499 & 556 & 0.785 & 0.936 \\
\midrule
JNLPBA (approx.) & 0.509 & 0.739 & 0.603 & 1{,}140 & 1{,}046 & 848 & 0.918 & 0.930 \\
\bottomrule
\end{tabular}
\end{adjustbox}
\caption{Standalone BERN2 normalized mention P/R/F1 and candidate-source overlap across all 2{,}000 sampled main-dataset documents. Across the three corpora with exact type mappings (BC5CDR, NCBI Disease, and BC2GM), micro-averaged BERN2 NER reaches 0.873 precision, 0.782 recall, and 0.825 F1, whereas JNLPBA is approximate because BERN2 merges gene and protein. ``Panel cov.'' and ``BERN2 cov.'' count gold mentions whose normalized key is surfaced by each source.}
\label{tab:bern2res}
\label{tab:bern2overlap}
\end{table*}

\begin{table*}[!htbp]
\centering
\scriptsize
\setlength{\tabcolsep}{2.5pt}
\begin{adjustbox}{max width=\textwidth}
\begin{tabular}{@{}llrrrrrrrrrr@{}}
\toprule
Workflow & Cand.\ source & Cands & Repr. & Ceiling & AUROC & AUPRC & Test P & Sel. & Row TP & FP & R$_{\mathrm{corpus}}$ \\
\midrule
LLM-8 PAVER-base & LLM-8 & 3{,}866 & 2{,}057 & 0.856 & 0.910 & 0.923 & 0.939 & 1{,}340 & 1{,}258 & 82 & 0.522 \\
BERN2 take-all & BERN2 & 2{,}199 & 1{,}772 & 0.737 & n/a & n/a & 0.806 & 2{,}199 & 1{,}772$^{\ddagger}$ & 427 & 0.737 \\
LLM-8 $\cup$ BERN2 merge & additive union & 6{,}065 & 2{,}166 & 0.901 & n/a & n/a & 0.836 & 1{,}583 & 1{,}323$^{\ddagger}$ & 260 & 0.550 \\
PAVER-Hybrid & merged union & 4{,}140 & 2{,}150 & 0.894 & 0.935 & 0.948 & 0.929 & 1{,}847 & 1{,}716 & 131 & 0.709 \\
\bottomrule
\end{tabular}
\end{adjustbox}
\caption{Candidate-generator and learned hybrid scoring comparison on the seed-42 test fold (2{,}404 gold mentions). Repr.\ counts multiset-covered gold occurrences (Ceiling = Repr.$/2{,}404$). PAVER-Hybrid trains a GBT over a deduplicated LLM-8\,$\cup$\,BERN2 pool where BERN2-only rows carry zero LLM votes and source indicators identify them, while overlap rows retain LLM features alongside BERN2 indicators. Row TP counts selected positive rows ($^{\ddagger}$for the two unfiltered workflows, multiset-credited gold mentions with FP equal to selected rows minus that count). $R_{\mathrm{corpus}}$ uses multiset accounting (1{,}705/2{,}404 = 0.709 for PAVER-Hybrid). Learned scorers use the unified tie-aware validation-P95 threshold rule (Appendix~\ref{app:budget}).}
\label{tab:hybrid_scorer_app}
\end{table*}

\section{Split Robustness and Cross-Dataset Transfer}
\label{app:robustness}
This appendix supports Section~\ref{sec:robustness}, reporting stability across 10 repeated document-level splits (Appendix~\ref{app:splits_10}) alongside nested leave-one-dataset-out (LODO) and unified five-target source-training transfer, including the source-frozen CHEMDNER check (Appendix~\ref{app:lodo_fail}).

\subsection{Repeated Document-Level Splits}
\label{app:splits_10}
Table~\ref{tab:robust} summarizes ranking and tie-aware P95 queue stability across 10 independent dataset-stratified 60/20/20 document-level splits. PAVER-base achieves the highest AUROC ($0.907\pm0.010$) and delivers feasible P95 queues on all 10 splits ($0.944\pm0.013$ precision, $0.565\pm0.064$ candidate recall, $1{,}321\pm161$ selected rows, $75\pm25$ false positives), whereas raw agreement, isotonic agreement, and aggregate-agreement logistic are feasible on only 3 of 10 splits and vote-pattern logistic on 4 of 10.

\begin{table*}[!htbp]
\centering
\footnotesize
\begin{tabular}{@{}lcccccc@{}}
\toprule
Scorer & AUROC & Feasible & P@95 & R$_{\mathrm{cand}}$@95 & Sel. & FP \\
\midrule
Raw agreement & 0.742$\pm$0.010 & 3/10 & 0.922$\pm$0.008 & 0.038$\pm$0.061 & 89$\pm$144 & 7$\pm$11 \\
Isotonic agreement & 0.741$\pm$0.010 & 3/10 & 0.922$\pm$0.008 & 0.038$\pm$0.061 & 89$\pm$144 & 7$\pm$11 \\
Vote-pattern logistic & 0.852$\pm$0.011 & 4/10 & 0.879$\pm$0.094 & 0.024$\pm$0.067 & 56$\pm$156 & 6$\pm$16 \\
Aggregate-agreement logistic & 0.846$\pm$0.010 & 3/10 & 0.922$\pm$0.008 & 0.038$\pm$0.061 & 89$\pm$144 & 7$\pm$11 \\
Non-agreement GBT & 0.875$\pm$0.010 & 10/10 & 0.953$\pm$0.014 & 0.372$\pm$0.144 & 868$\pm$350 & 42$\pm$25 \\
PAVER-logistic & 0.895$\pm$0.010 & 10/10 & 0.948$\pm$0.017 & 0.471$\pm$0.049 & 1{,}096$\pm$116 & 59$\pm$24 \\
\textbf{PAVER-base} & \textbf{0.907$\pm$0.010} & \textbf{10/10} & \textbf{0.944$\pm$0.013} & \textbf{0.565$\pm$0.064} & \textbf{1{,}321$\pm$161} & \textbf{75$\pm$25} \\
\bottomrule
\end{tabular}
\caption{Robustness over 10 document-level 60/20/20 splits (seeds 7, 13, 21, 42, 87, 101, 123, 256, 512, and 1000), reported as mean$\pm$sd under the tie-aware P95 threshold rule (Appendix~\ref{app:budget}). ``Feasible'' counts splits with a non-empty validation-P95 queue. P@95 averages over feasible splits, while $R_{\mathrm{cand}}$@95, Sel., and FP average over all 10 splits with empty queues counted as zero.}
\label{tab:robust}
\end{table*}

\subsection{Cross-Dataset Transfer}
\label{app:lodo_fail}
\label{app:lodo_nested}
\label{app:unified_transfer}
\label{app:chemdner}
\paragraph{Nested LODO across main corpora.}
Under nested LODO, each fold holds out one main dataset, trains on 75\% of documents from the remaining three datasets, and selects a frozen tie-aware P95 threshold on the inner 25\% source-validation split. Table~\ref{tab:lodo_fail_app} reports per-fold and macro-average results. PAVER-base outperforms raw agreement on every held-out corpus by 0.041--0.092 AUROC, raising macro AUROC from 0.791 to 0.851 (Brier 0.182, macro P@95 0.910, macro $R_{\mathrm{cand}}$@95 0.170), while PAVER-logistic reaches 0.856 macro AUROC (Brier 0.151, macro P@95 0.898, macro $R_{\mathrm{cand}}$@95 0.170). Raw and isotonic agreement (Brier 0.199 and 0.226) reach 0.95 source-validation precision only on the BC2GM fold (0.828 test precision, 0.049 macro $R_{\mathrm{cand}}$@95).

\begin{table*}[!htbp]
\centering
\scriptsize
\setlength{\tabcolsep}{3pt}
\begin{tabular}{@{}lp{0.15\textwidth}p{0.16\textwidth}rrrrrr@{}}
\toprule
Held-out & Types in test & Unseen-in-train & Prev. & Raw & GBT & Log. & P@95 & R$_{\mathrm{cand}}$@95 \\
 & & & & AUROC & AUROC & AUROC & (GBT) & (GBT) \\
\midrule
BC5CDR & chem., disease & chem. & 0.653 & 0.737 & 0.781 & 0.841 & 1.000 & 0.001 \\
NCBI Disease & disease & -- & 0.506 & 0.869 & 0.910 & 0.919 & 0.979 & 0.100 \\
BC2GM & gene & gene & 0.406 & 0.766 & 0.857 & 0.828 & 0.773 & 0.413 \\
JNLPBA & protein, DNA, RNA, cell line, cell type & protein, DNA, RNA, cell line, cell type & 0.399 & 0.794 & 0.853 & 0.837 & 0.889 & 0.164 \\
\midrule
Macro-4 mean & -- & -- & -- & 0.791 & 0.851 & \textbf{0.856} & 0.910 & 0.170 \\
\bottomrule
\end{tabular}
\caption{Nested LODO per-fold and macro-average results, separating ranking transfer (Raw, PAVER-base GBT, and PAVER-logistic AUROC) from frozen tie-aware operating-point transfer (P@95 and $R_{\mathrm{cand}}$@95 for PAVER-base). ``Unseen-in-train'' lists target entity types absent from the three source corpora.}
\label{tab:lodo_fail_app}
\label{tab:lodo_main}
\end{table*}

\paragraph{Unified five-target source-training transfer and CHEMDNER check.}
To compare structured scorers, vote aggregators, and fine-tuned contextual encoders on identical source partitions across all five targets, we run a separate unified source-training protocol. For each held-out target, every method fits solely on the frozen seed-42 training rows of the remaining source corpora, selects its tie-aware P95 threshold on those source corpora's frozen validation rows, and evaluates on all candidate rows of the held-out corpus: BC5CDR (2{,}846 source train / 1{,}027 val / 13{,}938 target), NCBI Disease (10{,}661 / 3{,}557 / 911), BC2GM (10{,}429 / 3{,}492 / 1{,}282), JNLPBA (9{,}610 / 3{,}216 / 2{,}681), and CHEMDNER (11{,}182 / 3{,}764 / 4{,}888). Contextual encoders follow the unified fine-tuning settings of Appendix~\ref{app:ctx_ablation} (seed 42). On the never-trained CHEMDNER benchmark (4{,}888 rows, 1{,}974 positives, 0.404 prevalence), applying the main-dataset PAVER-base model and its frozen tie-aware P95 threshold (0.8967) unchanged yields 0.933 AUROC, 0.873 AUPRC, and 1{,}588 selected rows (200 FP, 0.874 precision, 0.703 $R_{\mathrm{cand}}$), compared with 0.764 AUROC, 0.692 AUPRC, and an empty P95 queue for raw agreement.

Table~\ref{tab:unified_transfer_auroc} gives five-target AUROC and paired differences. PAVER-base (0.869 five-target macro AUROC) beats raw agreement on every target (+0.040 to +0.169, macro +0.083 [0.074, 0.092]) and exceeds BioBERT (0.633), BiomedBERT (0.690), and ModernBERT-bio (0.701) by 0.168--0.236 macro AUROC. Pure vote models and PAVER-logistic attain slightly higher macro AUROC (0.875--0.882, driven mainly by the 2{,}846-row BC5CDR source fold where simpler vote models regularize strongly), but Table~\ref{tab:unified_transfer_p95} shows that discrete vote-score blocks severely restrict threshold transfer: Weighted-vote NB returns empty P95 queues on three of five targets and vote-pattern logistic selects only 25--123 rows per target, whereas PAVER-logistic and PAVER-base deliver large, usable queues across all five corpora. Fine-tuned encoders return empty or zero-precision P95 queues on BC2GM and JNLPBA. Table~\ref{tab:unified_transfer_bytype} breaks AUROC down by entity type, confirming that encoders drop to 0.202--0.760 whenever a target type is absent from source training and recover on seen types such as CHEMDNER chemicals (0.925 for BiomedBERT vs.\ 0.933 for PAVER-base).

\begin{table*}[!htbp]
\centering
\scriptsize
\setlength{\tabcolsep}{2.5pt}
\begin{adjustbox}{max width=\textwidth}
\begin{tabular}{@{}lrrrrrrr@{}}
\toprule
Method & BC5CDR & NCBI Dis. & BC2GM & JNLPBA & CHEMDNER & MACRO-4 & MACRO-5 \\
 & (13{,}938) & (911) & (1{,}282) & (2{,}681) & (4{,}888) & & \\
\midrule
Raw agreement & 0.737 & 0.869 & 0.766 & 0.794 & 0.764 & 0.791 & 0.786 \\
Weighted-vote NB & 0.824 & 0.928 & 0.845 & 0.861 & 0.918 & 0.864 & 0.875 \\
Vote-pattern logistic & 0.834 & \textbf{0.928} & 0.851 & \textbf{0.863} & 0.934 & \textbf{0.869} & \textbf{0.882} \\
PAVER-logistic & \textbf{0.854} & 0.918 & 0.831 & 0.836 & \textbf{0.936} & 0.860 & 0.875 \\
PAVER-base & 0.793 & 0.909 & \textbf{0.854} & 0.857 & 0.933 & 0.853 & 0.869 \\
BioBERT & 0.408 & 0.727 & 0.601 & 0.557 & 0.875 & 0.573 & 0.633 \\
BiomedBERT & 0.484 & 0.799 & 0.708 & 0.535 & 0.925 & 0.631 & 0.690 \\
ModernBERT-bio & 0.433 & 0.815 & 0.760 & 0.591 & 0.908 & 0.650 & 0.701 \\
\midrule
\multicolumn{8}{@{}l}{\emph{Paired AUROC contrast: PAVER-base minus baseline [95\% CI]}} \\
$-$ Raw agreement & $+$.056 [.040, .072] & $+$.040 [.022, .058] & $+$.088 [.066, .111] & $+$.063 [.045, .081] & $+$.169 [.143, .195] & $+$.062 [.052, .071] & $+$.083 [.074, .092] \\
$-$ Weighted-vote NB & $-$.031 [$-$.041, $-$.022] & $-$.019 [$-$.031, $-$.007] & $+$.009 [$-$.003, .021] & $-$.004 [$-$.013, .005] & $+$.016 [.000, .029] & $-$.011 [$-$.017, $-$.006] & $-$.006 [$-$.011, $-$.001] \\
$-$ Vote-pattern log. & $-$.042 [$-$.048, $-$.035] & $-$.019 [$-$.031, $-$.007] & $+$.003 [$-$.009, .016] & $-$.006 [$-$.015, .002] & $-$.001 [$-$.016, .011] & $-$.016 [$-$.021, $-$.011] & $-$.013 [$-$.018, $-$.008] \\
$-$ PAVER-logistic & $-$.062 [$-$.078, $-$.044] & $-$.009 [$-$.020, .003] & $+$.023 [.009, .038] & $+$.021 [.012, .030] & $-$.003 [$-$.010, .004] & $-$.007 [$-$.013, .000] & $-$.006 [$-$.011, $-$.000] \\
$-$ BioBERT & $+$.385 [.359, .409] & $+$.182 [.145, .224] & $+$.252 [.211, .295] & $+$.300 [.270, .332] & $+$.059 [.036, .083] & $+$.280 [.261, .298] & $+$.236 [.220, .251] \\
$-$ BiomedBERT & $+$.309 [.285, .332] & $+$.110 [.081, .140] & $+$.146 [.110, .183] & $+$.322 [.291, .354] & $+$.009 [$-$.008, .023] & $+$.222 [.206, .238] & $+$.179 [.167, .192] \\
$-$ ModernBERT-bio & $+$.359 [.336, .381] & $+$.095 [.063, .127] & $+$.094 [.066, .122] & $+$.266 [.235, .297] & $+$.026 [.006, .045] & $+$.203 [.189, .217] & $+$.168 [.155, .180] \\
\bottomrule
\end{tabular}
\end{adjustbox}
\caption{Unified five-target source-training transfer AUROC and paired document-bootstrap differences (2{,}000 resamples). MACRO-4 averages over the four main corpora, and MACRO-5 includes CHEMDNER.}
\label{tab:unified_transfer_auroc}
\label{tab:chemdner}
\end{table*}

\begin{table*}[!htbp]
\centering
\scriptsize
\setlength{\tabcolsep}{3.5pt}
\begin{tabular}{@{}lccccc@{}}
\toprule
Method (Sel./FP, Test P) & BC5CDR & NCBI Dis. & BC2GM & JNLPBA & CHEMDNER \\
\midrule
Raw agreement & empty & empty & 122/21 (.828) & 190/19 (.900) & empty \\
Weighted-vote NB & empty & empty & 183/48 (.738) & 208/21 (.899) & empty \\
Vote-pattern logistic & 112/12 (.893) & 25/2 (.920) & 123/22 (.821) & 30/2 (.933) & 61/9 (.852) \\
PAVER-logistic & 3{,}660/245 (.933) & 133/5 (.962) & 296/65 (.780) & 334/43 (.871) & 1{,}593/187 (.883) \\
PAVER-base & 2{,}742/427 (.844) & 95/3 (.968) & 311/69 (.778) & 438/62 (.858) & 1{,}588/200 (.874) \\
BioBERT & empty & 94/25 (.734) & 44/44 (.000) & 76/76 (.000) & 1{,}242/186 (.850) \\
BiomedBERT & empty & 41/12 (.707) & 17/17 (.000) & 9/9 (.000) & 1{,}737/264 (.848) \\
ModernBERT-bio & empty & 300/59 (.803) & empty & 54/45 (.167) & 1{,}441/179 (.876) \\
\bottomrule
\end{tabular}
\caption{Source-validation tie-aware P95 threshold transfer under the unified five-target protocol, reported as selected rows / false positives (empirical precision). Discrete vote-score blocks leave vote-only baselines empty or very small, whereas PAVER-logistic and PAVER-base deliver large queues across all five targets.}
\label{tab:unified_transfer_p95}
\end{table*}

\begin{table*}[!htbp]
\centering
\scriptsize
\setlength{\tabcolsep}{2.5pt}
\begin{adjustbox}{max width=\textwidth}
\begin{tabular}{@{}llrcrrrrrrrr@{}}
\toprule
Target & Entity type & Rows & Seen & Raw & NB & Vote-log. & PAVER-log. & PAVER-base & BioBERT & BiomedBERT & ModBERT \\
\midrule
BC5CDR & chemical & 7{,}355 & No & 0.752 & 0.861 & 0.883 & 0.875 & 0.851 & 0.397 & 0.410 & 0.376 \\
BC5CDR & disease & 6{,}583 & Yes & 0.722 & 0.790 & 0.794 & 0.827 & 0.768 & 0.468 & 0.726 & 0.583 \\
NCBI Dis. & disease & 911 & Yes & 0.869 & 0.928 & 0.928 & 0.918 & 0.909 & 0.727 & 0.799 & 0.815 \\
BC2GM & gene & 1{,}282 & No & 0.766 & 0.845 & 0.851 & 0.831 & 0.854 & 0.601 & 0.708 & 0.760 \\
JNLPBA & protein & 1{,}410 & No & 0.810 & 0.867 & 0.866 & 0.836 & 0.863 & 0.552 & 0.569 & 0.585 \\
JNLPBA & cell\_type & 648 & No & 0.831 & 0.869 & 0.857 & 0.870 & 0.869 & 0.616 & 0.462 & 0.559 \\
JNLPBA & DNA & 388 & No & 0.641 & 0.757 & 0.795 & 0.711 & 0.748 & 0.369 & 0.444 & 0.516 \\
JNLPBA & cell\_line & 166 & No & 0.706 & 0.839 & 0.854 & 0.786 & 0.862 & 0.321 & 0.347 & 0.361 \\
JNLPBA & RNA & 69 & No & 0.687 & 0.820 & 0.871 & 0.793 & 0.830 & 0.301 & 0.202 & 0.398 \\
CHEMDNER & chemical & 4{,}888 & Yes & 0.764 & 0.918 & 0.934 & 0.936 & 0.933 & 0.875 & 0.925 & 0.908 \\
\bottomrule
\end{tabular}
\end{adjustbox}
\caption{Per-entity-type transfer AUROC under the unified five-target protocol. ``Seen'' indicates whether the entity type appeared in the source training corpora. Fine-tuned encoders degrade sharply on unseen entity types (0.202--0.760) while recovering when target types overlap training.}
\label{tab:unified_transfer_bytype}
\end{table*}

\section{Error Audit and Prompt Sensitivity}
\label{app:audit}
This appendix provides the unanimous false-positive error breakdown (Appendix~\ref{app:fp_audit}) and open-weight prompt-sensitivity check (Appendix~\ref{app:promptsens}) referenced in Section~\ref{sec:discussion} and the Limitations section.

\subsection{Unanimous False-Positive Audit}
\label{app:fp_audit}
To support targeted annotation review, the artifact release will include four candidate audit sheets with rule-based heuristic categories: Set A covers all 90 unanimous false positives (out of 1{,}496 unanimous candidates at $k{=}8$ across the four main datasets) under multiset normalized matching, Set B covers 358 high-agreement false positives ($k\in\{6,7\}$), Set C samples 200 minority true positives ($k\leq2$), and Set D samples 200 closed-versus-open disagreement candidates, alongside stratified blank manual-review templates for unanimous false positives (50 cases) and span alignment (100 cases). Table~\ref{tab:fp_audit_app} summarizes Set A. Nearly three-quarters (66 of 90, 73.3\%) are flagged as mention boundary mismatches and another 14.4\% (13 cases) as aliases or synonyms absent from the gold surface, indicating that high-consensus disagreements largely reflect corpus boundary conventions rather than fabricated entities.

\begin{table}[!htbp]
\centering
\footnotesize
\begin{tabular}{@{}lrr@{}}
\toprule
Heuristic category & Count & \% \\
\midrule
Boundary mismatch & 66 & 73.3 \\
Alias / synonym not in gold & 13 & 14.4 \\
Type confusion & 7 & 7.8 \\
Possible gold omission & 3 & 3.3 \\
Multiset overflow & 1 & 1.1 \\
\midrule
Total & 90 & 100.0 \\
\bottomrule
\end{tabular}
\caption{Rule-based heuristic category distribution across all 90 unanimous ($k{=}8$) false positives (out of 1{,}496 unanimous candidates across the four main datasets) under multiset normalized matching, ordered by count (zero cases were flagged as confirmed false positives or broader/narrower concepts). ``Multiset overflow'' denotes keys emitted by the panel more times than they occur in the gold annotation.}
\label{tab:fp_audit_app}
\end{table}
\end{document}